\documentclass[11pt]{article}

\usepackage[]{acl}

\usepackage{times}
\usepackage{latexsym}

\usepackage[T1]{fontenc}

\usepackage[utf8]{inputenc}

\usepackage{microtype}

\usepackage{inconsolata}

\usepackage{graphicx}

\usepackage{xcolor}

\usepackage[most]{tcolorbox}

\newtcolorbox{rqbox}{enhanced, colback=gray!10, frame hidden, arc=3pt,
  borderline={0.8pt}{0pt}{black!60, dotted}, left=5pt, right=5pt, top=3pt, bottom=3pt,
  before skip=4pt, after skip=4pt}

\usepackage{booktabs}

\title{Invisible Script: Language Identification Systems\\Do Not Recognise Hausa Written in Ajami}

\author{
  \textbf{Abdulhamid Abubakar\textsuperscript{1}},
  \textbf{Abubakar Auwal Khalid\textsuperscript{2}},
  \textbf{Faisal Adam\textsuperscript{3}},
  \textbf{Sukairaj Hafiz Imam\textsuperscript{4}},
\\
  \textbf{Abubakar Muhammad Muhammad\textsuperscript{5}},
  \textbf{Idris Abdulmumin\textsuperscript{6}},\\
  \textbf{Tajuddeen Gwadabe\textsuperscript{7}},
  \textbf{Shamsuddeen Hassan Muhammad \textsuperscript{8}}
\\
\\
  \textsuperscript{1}Nasarawa State University Keffi ,
  \textsuperscript{2}Usmanu Danfodiyo University Sokoto,\\
  \textsuperscript{3}Maryam Abacha American University of Nigeria,
  \textsuperscript{4}King Mongkut's University of Technology Thonburi,\\
  \textsuperscript{5}Northwest University Kano,
  \textsuperscript{6}University of Pretoria,\\
  \textsuperscript{7}Masakhane Research Foundation,
  \textsuperscript{8}Imperial College London
}

\begin{document}
\maketitle

\begin{abstract}
Hausa is written in Latin script (Boko) and in an Arabic-derived script (Ajami). Language
identification (LID), the first filter of web-corpus construction, models Boko; what it does
with Ajami has not, to our knowledge, been measured. We audit the labels of eleven LID
tools, test them, six open-weight LLMs and four vision-language models on verse-aligned
Boko/Ajami Bible text and handwritten manuscripts, and retrain OpenLID with a Hausa Ajami
class. No tool release we evaluate has a label for Hausa in Arabic script, so none
identifies it: script-aware tools confidently call it Kanuri in Arabic script, a label
OpenLID ties to the vowel marks but withholds from fully vowelled Arabic. The LLMs and
vision-language models name Hausa for at most 4.1\% of Ajami verses and 10\% of page images,
against 95.8--100\% for Latin script. The added class recovers 96\% of 2,458 manuscript
lines containing a Hausa-only letter (81\% of lines without one), with at most 1.6\% false
positives on the languages we test. Recall depends on encoding: rewriting three letters of
the Bible training text raises manuscript recall from 55\% to 97\%. A GlotLID label
released during this work finds every Bible verse but half of the manuscript lines.
Few-shot prompting labels up to 47\% of Fulfulde Ajami lines as Hausa. Hausa Ajami needs a
label trained across encoding conventions and tested on sibling Ajami languages. Code and
prediction logs will be released upon acceptance.
\end{abstract}

\section{Introduction}

Language identification (LID) is the opening filter of multilingual corpus pipelines
\citep{caswell-etal-2020-language,kreutzer-etal-2022-quality}. Documents are labelled by
an LID model and kept when the predicted label's confidence passes a threshold
\citep{kargaran-etal-2024-glotcc,penedo-etal-2025-fineweb2}. Text the model cannot label
correctly is lost to its language before any other processing.

Hausa, spoken by tens of millions of people in West Africa
\citep{evans-warrenrothlin-2018-hausa}, is written in Latin script (Boko) and in Ajami, an
adaptation of the Arabic script with a long manuscript tradition and continuing use in
print, signage and religious and educational material
\citep{warrenrothlin-2014-scripts,ngom-etal-2025-reader}. LID tools that support Hausa
model its Latin script; whether they recognise Ajami has not, to our knowledge, been measured.

We ask four questions:
\begin{rqbox}
\textbf{RQ1:} Can current LID systems output Hausa in Arabic script at all?\\
\textbf{RQ2:} Do they identify Ajami Hausa as Hausa, and if not, what do they call it and
why?\\
\textbf{RQ3:} Can a character n-gram classifier separate Hausa Ajami from other
Arabic-script languages, including Fulfulde Ajami?\\
\textbf{RQ4:} Does adding the missing category fix the failure, at what cost to other
languages, and does it handle Hausa mixed with Arabic?
\end{rqbox}

Our contributions are: (1) a label audit of eleven LID systems and a script-isolating
evaluation on verse-aligned Boko/Ajami pairs, replicated on handwritten manuscripts
and extended to LLMs and vision-language models; (2) evidence, by intervention,
training-data measurement and a vowelled-Arabic control, of why the text is filed as
Kanuri; (3) evidence that separating Hausa Ajami is easy within one corpus
and hard across corpora and encodings; and (4) remediation experiments on OpenLID v1--v3,
AfroLID and two LLMs, with size-matched and encoding-controlled training pools, and a test
of the Hausa Ajami label added to GlotLID during this work.

\section{Background and Related Work}

\paragraph{Ajami.} Ajami denotes Arabic-script orthographies for African languages
\citep{mumin-versteegh-2014-arabic}. Hausa Ajami adds letters and modifies dotting, and
draws on both the Warsh and \d{H}af\d{s} Qur'anic traditions.
\citet{evans-warrenrothlin-2018-hausa} report that ``there is no standard system of using
ajami, and different writers may use letters with different values''. They also record
that in 2015 a committee of the Ajamin Hausa Bible Translation Project of the Bible
Society of Nigeria agreed an Ajami orthography for Bible publishing. Unicode encodes
dedicated Warsh letters (U+08BB--U+08BD, Arabic Extended-A; \citealp{evans-2014-warsh}),
but much digital Ajami writes the same letters with other code points (\S\ref{sec:frag}).

\paragraph{LID coverage.} GlotLID \citep{kargaran-etal-2023-glotlid} and OpenLID
\citep{burchell-etal-2023-open,fedorova-etal-2026-openlid} label hundreds to thousands of
language--script pairs, and AfroLID \citep{adebara-etal-2022-afrolid} covers over 500
African languages. GlotLID's training data is filtered with GlotScript, a resource of
admissible scripts per language \citep{kargaran-etal-2024-glotscript}, and GlotLID is the
LID model of the GlotCC and FineWeb2 corpora
\citep{kargaran-etal-2024-glotcc,penedo-etal-2025-fineweb2}. Audits of web corpora have
documented mislabelled and wrong-language data for low-resource languages
\citep{caswell-etal-2020-language,kreutzer-etal-2022-quality}, and standard test sets
overestimate LID accuracy on web text \citep{ortizsuarez-etal-2026-commonlid}.

\paragraph{Arabic-script LID and missing labels.} PALI \citep{ahmadi-etal-2023-pali}
benchmarks LID for Perso-Arabic scripts, and PARME \citep{ahmadi-etal-2025-parme} provides
data for low-resource Middle Eastern varieties; neither covers African Ajami.
\citet{ahmadi-sennrich-2026-language} model non-standard varieties as geolects, below the
language-level label inventories of current LID tools. KazakhOCR
\citep{gagnier-etal-2026-kazakhocr} reports that vision-language models did not recognise
Arabic-script Kazakh as Kazakh, labelling it Arabic, Farsi or Kurdish, and
\citet{madhani-etal-2023-bhasa} built the first LID for romanized Indic text. We study a
digraphic African language, where the missing category is a whole script.

\section{Data}
\label{sec:data}

\paragraph{Bible.} Our main text corpus is the Hausa Bible released with AjamiMorph
\citep{bharati-etal-2026-ajamimorph}, with parallel Boko and Ajami columns (we pin the
commit and file hash). After NFC normalisation, digit removal, a 0.8--1.25 word-ratio
filter with a six-word floor, deduplication and removal of 332 rows that hold whole
chapters, 14,268 verse pairs remain. We evaluate a 1,000-pair sample (seed 42) and three
200-verse length strata; all results also hold on the full 14,268 pairs, within 0.1
points. The Ajami column is not a transliteration of the Boko column. Its wording differs,
and only 14.9\% of verse pairs have the same number of words; the Ajami side has more words
in 25.5\% and fewer in 59.6\%. The pairs therefore hold language and content fixed, but not
wording. We evaluate the text as released, without normalisation, as a corpus pipeline would
see it. The release does not document its source edition or how its Ajami was produced, so
we cannot rule out conversion by rule from another Boko edition (see Limitations).

\paragraph{Manuscripts.} We use the gold transcriptions of the Ajami handwritten text
recognition dataset of \citet{yousuf-etal-2025-ajami}: 5,128 Hausa and 757 Fulfulde lines,
mostly from poems (CC BY 4.0). A manuscript's folder names its language, but single lines
may be Arabic formulae or quotations. Our headline set is therefore the 2,458 unique
Hausa lines containing a Hausa-only mark (U+065C for /e/, or U+069F for /ts/), and 242
Fulfulde lines selected the same way. A reader of Hausa Ajami judged 60 lines without
seeing our labels. All 20 sampled marked lines were Hausa (95\% CI 83.9--100), as were
all 20 unmarked lines, so excluding the latter is conservative. 58 of 60 transcriptions
were judged plausible and none wrong. Lines our rule had labelled ``Arabic-like'' were
Arabic only 10 of 20 times, so we do not use them as a negative control.

\paragraph{Contrasts.} FLORES-200 \citep{nllb-2022} supplies Arabic, Persian, Urdu,
Central Kurdish, Sindhi and Central Kanuri (\texttt{knc\_Arab}); the Fulfulde manuscript
lines are a sibling Ajami language.

\paragraph{Page images.} For vision-language models we use the 69 Ajami text images
(``plates'') of the \textit{Hausa Ajami Reader} \citep{ngom-etal-2025-reader}, spanning
agriculture, letters, health, history and religion, public signs and newspapers. 19 plates
also show Latin text, 11 of them Latin-script Hausa (one cover reads ``HAUSA AJAMI''), so
our headline uses the 50 Ajami-only plates. As a Latin-script control we photographed 20
printed Boko transcription pages of the same Reader, and also rendered them as clean
images. The Reader is cited and none of its pages are reproduced here.

\section{Methodology}
\label{sec:method}

We treat LID as the first stage of a corpus pipeline. The design holds the language fixed
and varies the script, then follows the failure from what systems can output to whether it
can be fixed. We study eleven LID tools, six open-weight LLMs and four vision-language
models, all run locally with pinned model files (Appendix~\ref{app:repro}).
\begin{itemize}
  \item \textbf{RQ1 (\S\ref{sec:rq1}):} label inventories read from the installed models.
  \item \textbf{RQ2 (\S\ref{sec:rq2}):} verse-aligned Boko/Ajami pairs, so only the script
        differs, replicated on manuscripts, text prompts and page images.
  \item \textbf{Causes (\S\ref{sec:why}):} interventions on vowel marks and code points,
        and measurement of released training data.
  \item \textbf{RQ3 (\S\ref{sec:rq3}):} a cue-free character n-gram classifier, tested
        within the Bible and across corpora.
  \item \textbf{RQ4 (\S\ref{sec:rq4}):} a Hausa Ajami class added to OpenLID and AfroLID,
        and few-shot LLM prompts, with size-matched training pools.
\end{itemize}
The main measure is the percentage of inputs identified as Hausa: any Hausa label for the
released LID tools, an answer naming Hausa for the LLMs, and \texttt{hau\_Arab} (or AfroLID's
script-less \texttt{hau}) for the systems of RQ4. We
report 95\% Wilson intervals \citep{wilson-1927}, exact McNemar tests for paired comparisons
\citep{mcnemar-1947} with Holm correction \citep{holm-1979}, and, for RQ4, cluster-bootstrap
intervals. Every number is computed by script from saved prediction logs and re-derived by
a separately written consistency check (Appendix~\ref{app:audit}).

\section{RQ1: Can Systems Output Hausa in Arabic Script?}
\label{sec:rq1}

We test GlotLID v3 and v4 \citep{kargaran-etal-2023-glotlid}, OpenLID v1--v3
\citep{burchell-etal-2023-open,fedorova-etal-2026-openlid}, AfroLID 1.5
\citep{adebara-etal-2022-afrolid}, CLD3 \citep{cld3}, fastText lid.176
\citep{joulin-etal-2017-bag}, langdetect \citep{langdetect}, py3langid \citep{py3langid}
(a fork of langid.py; \citealp{lui-baldwin-2012-langid}) and lingua \citep{lingua}, and
read each label inventory from the installed model (Table~\ref{tab:labels}).

\begin{table}[t]
\centering\small
\begin{tabular}{@{}lrl@{}}
\toprule
System & Labels & Hausa label \\
\midrule
GlotLID v3 / v4 & 2,102 / 2,060 & \texttt{hau\_Latn} \\
OpenLID v1 / v2 / v3 & 201 / 200 / 195 & \texttt{hau\_Latn} \\
AfroLID 1.5 & 518 & \texttt{hau} (no script) \\
CLD3 & n/a & \texttt{ha} (empirical) \\
fastText, langdetect, & 176, 55, & none \\
\quad py3langid, lingua & 97, 75 & \\
\midrule
py3langid 0.4.0$^\ast$ & 140 & \texttt{ha} (no script) \\
GlotLID v4 (2nd)$^\dagger$ & 2,580 & \texttt{hau\_Latn}/\texttt{\_Arab} \\
\bottomrule
\end{tabular}
\caption{Label inventories read from the installed models. No system has a label for
Hausa in Arabic script. GlotLID v4 is its first release (November 2026, tag
\texttt{v4-first}). $^\ast$Released after our main runs (we test 0.2.2 throughout);
checked separately in \S\ref{sec:rq2}. $^\dagger$Released on 15 December 2026; tested in
\S\ref{sec:rq4}.}
\label{tab:labels}
\end{table}

No system we evaluate can output Hausa in Arabic script. The script-aware models, GlotLID
and OpenLID, carry only \texttt{hau\_Latn}; OpenLID's inventory shrank across versions
without gaining one. A second GlotLID v4 release, published as we finished, adds
\texttt{hau\_Arab} among 554 new labels, without naming its source; we test it in
\S\ref{sec:rq4}. The metadata layer does record the script.
GlotScript-R, recounted from its resource file, lists 8,035 languages, of which only 321
(4.0\%) have Arabic as a MAIN script (attested by at least two of its three sources), and
Hausa is one of them (MAIN: Arab, Latn, Brai). The resource that filters GlotLID's
training data thus lists Hausa as written in Arabic script, while the model built on it
has no such label, most plausibly because no labelled training data exists.

\section{RQ2: Is Ajami Hausa Identified as Hausa?}
\label{sec:rq2}

\begin{table*}[t]
\centering\small
\resizebox{\linewidth}{!}{%
\begin{tabular}{@{}lrrlr@{}}
\toprule
System & Boko & Ajami & What the Ajami side is labelled as & Conf.\ when wrong \\
\midrule
OpenLID v1 & 100.0 & 0.0 & Kanuri (\texttt{knc\_Arab}) 98.7\% & 0.985 \\
OpenLID v2 & 99.9 & 0.0 & \texttt{knc\_Arab} 97.7\%, Arabic 2.1\% & 0.963 \\
OpenLID v3 & 99.9 & 0.0 & \texttt{knc\_Arab} 98.5\%, Arabic 1.4\% & 0.971 \\
GlotLID v3 & 99.7 & 0.0 & \texttt{knc\_Arab} 93.9\%, Fulfulde (\texttt{fuv\_Arab}) 4.2\% & 0.905 \\
GlotLID v4 & 100.0 & 0.0 & \texttt{knc\_Arab} 73.9\%, \texttt{fuv\_Arab} 15.8\%, Arabic 10.1\% & 0.713 \\
AfroLID 1.5 & 99.8 & 0.6 & Sar 54.5\%, Fulfulde 16.6\%, Tarifit 15.5\% & 0.718 \\
CLD3 & 99.6 & 0.0 & Arabic 84.3\%, Sindhi 12.7\% & 0.848 \\
langdetect$^\dagger$ / py3langid$^\dagger$ & -- & 0.0 & Arabic 99.7\% / Arabic 63.5\%, Urdu 36.5\% & 0.989 / 0.985 \\
lingua$^\dagger$ / fastText$^\dagger$ & -- & 0.0 & Arabic 67.4\%, Persian 27.7\% / Arabic 83.5\%, Persian 9.4\% & 0.545 / 0.435 \\
\bottomrule
\end{tabular}}
\caption{Percentage of 1,000 verse-aligned pairs identified as Hausa, by script, and what
the Ajami side is called instead. 0 of 1,000 has a 95\% Wilson upper bound of 0.38\%
\citep{wilson-1927}. $^\dagger$No Hausa label.}
\label{tab:bible}
\end{table*}

\begin{figure*}[t]
\centering
\includegraphics[width=0.85\textwidth]{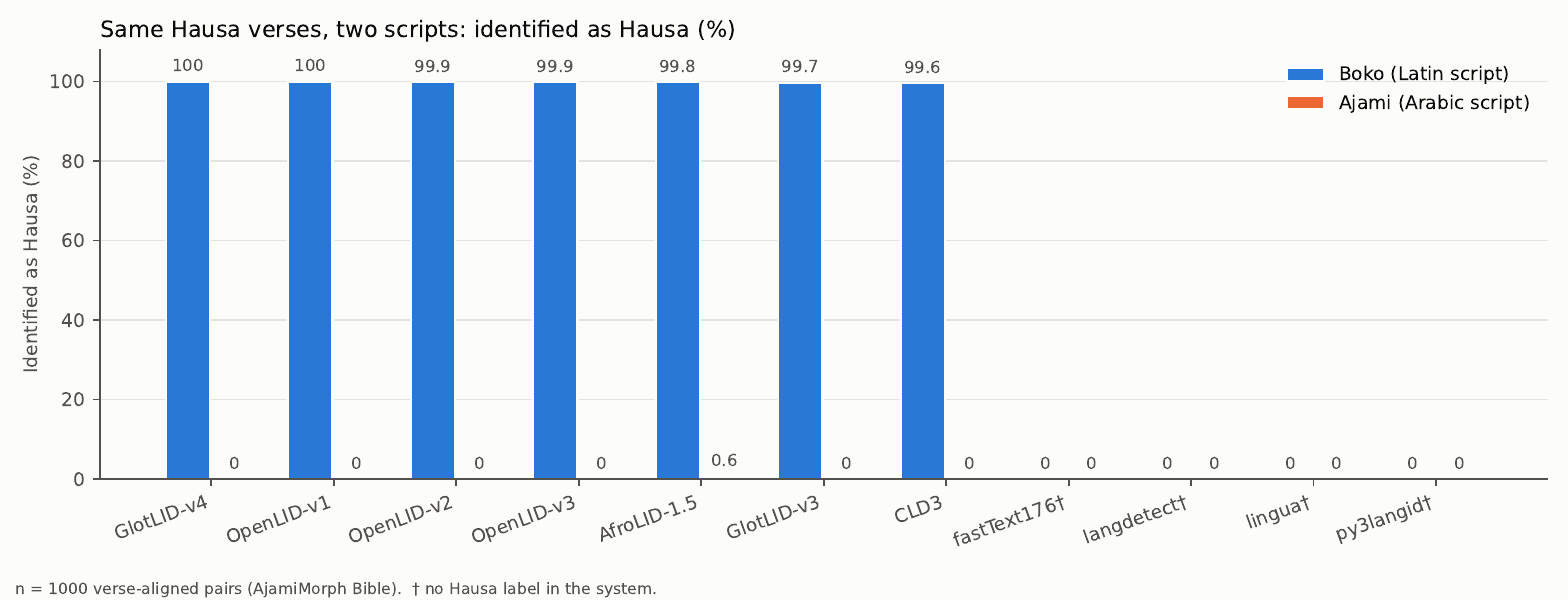}
\caption{The same 1,000 Hausa verses in two scripts: percentage identified as Hausa.
$\dagger$: no Hausa label.}
\label{fig:bible}
\end{figure*}

\paragraph{LID tools on the Bible.} As RQ1 predicts, no tool identifies the Ajami side:
every system with a Hausa label identifies Boko 99.6--100\% of the time and Ajami
0--0.6\% of the time (Table~\ref{tab:bible}, Figure~\ref{fig:bible}). The measurement that
matters is what the text is called instead. The Boko scores, from the same runs, also show
that the 0\% is not a failed run; the four tools without a Hausa label returned a valid
label for every input, and the loader stops if more than 1\% of predictions raise
(Appendix~\ref{app:errors}). AfroLID, whose \texttt{hau} label has no script, knows Hausa
(99.8\% on Boko) and fails on Ajami (0.6\%). Its rare \texttt{hau} on Arabic script is not
recognition, since it also calls most Persian and Urdu sentences Hausa (\S\ref{sec:rq4}).
Input length does not explain the failure: Ajami stays at 0--2\% in all three length
strata. The errors
are confident and concentrated: script-aware tools mostly label Ajami Hausa as Kanuri in
Arabic script, and their mean confidence on wrong predictions is 0.71--0.99, high enough
to pass typical corpus filters. Script-blind tools mostly say Arabic. The newest py3langid
(0.4.0), retrained with a Hausa label, identifies all 1,000 Boko verses and none of the
Ajami verses or manuscript lines as Hausa; it calls every Ajami verse Arabic, with mean
confidence 0.995. A Hausa label alone does not make Ajami Hausa recognisable.

\paragraph{Handwritten manuscripts.} On the 2,458 marked Hausa lines, ten systems identify
Hausa 0.0\% of the time (95\% CI upper bound 0.16\%) and AfroLID 3.7\% [3.0, 4.5]. Across
all manuscript lines, AfroLID's hits fall from 13.7\% on lines of at most four words to
0\% on lines over 12 words, which suggests short-input noise rather than recognition.
Kanuri remains the most common label for script-aware tools (OpenLID v1/v2/v3
73.4/72.1/60.3\%, GlotLID v4 46.3\%, v3 31.7\%). Fulfulde offers a contrast: on the 242
Fulfulde Ajami lines, the tools whose inventories include an Arabic-capable Fulfulde label
find Fulfulde (GlotLID v3 38.4\% [32.5, 44.7], v4 32.6\%, AfroLID 40.5\%), while OpenLID,
which has none, finds it 0\% of the time. This is consistent with RQ1: the same script and
manuscript tradition is partly recognised when the label exists. The comparison is
observational, and the Fulfulde line labels were not reader-checked.

\paragraph{LLMs.} We prompted six open-weight models run locally at temperature 0, with
quantised weights (Q4--Q8; file hashes recorded for five of the six, Appendix~\ref{app:repro}):
Qwen 3.6 35B-A3B \citep{qwen36-2026},
Gemma 4 31B \citep{gemma4-2026}, Mistral Small 3.2 24B \citep{mistral-small-32-2025}, Aya
Expanse 32B \citep{dang-etal-2024-ayaexpanse}, and Tiny Aya Global and Earth
\citep{salamanca-etal-2026-tinyaya}, whose model cards list Hausa. An \emph{open} prompt
asks ``What language is the following text written in?'' for a language and a script; a
\emph{closed} prompt asks the model to choose among Arabic, Fulfulde, Hausa, Kanuri,
Kurdish, Persian, Sindhi, Urdu and Other. A blind human check of 30 sampled answers agreed
with our parser on all 30, and a second, separately written parser agreed with it on whether
each of the 67,568 answers says Hausa.

\begin{table}[t]
\centering\small
\setlength{\tabcolsep}{4pt}
\begin{tabular}{@{}lrrrrr@{}}
\toprule
& \multicolumn{3}{c}{Open} & \multicolumn{2}{c}{Closed (Ajami)} \\
\cmidrule(lr){2-4}\cmidrule(l){5-6}
Model & Ajami & Boko & MS & Hausa & Kanuri \\
\midrule
Qwen 3.6 & 4.1 & 99.3 & 0.1 & 5.8 & 42.1 \\
Gemma 4 & 0.2 & 99.5 & 0.0 & 0.0 & 68.4 \\
Mistral Small 3.2 & 0.0 & 98.1 & 0.0 & 1.1 & 0.4 \\
Aya Expanse & 0.0 & 96.4 & 0.0 & 0.4 & 0.0 \\
Tiny Aya Global & 0.0 & 95.8 & 0.0 & 6.3 & 0.0 \\
Tiny Aya Earth & 0.0 & 96.9 & 0.0 & 3.2 & 0.1 \\
\bottomrule
\end{tabular}
\caption{LLMs, reasoning off: percentage answering Hausa (Kanuri in the last column).
Bible $n$ = 1,000; manuscripts (MS) $n$ = 2,458.}
\label{tab:llm}
\end{table}

Asked openly, no model names Hausa for more than 4.1\% of Ajami verses, against
95.8--99.5\% for the Boko side (Table~\ref{tab:llm}); both Tiny Aya models score 0 of
1,000. Most answers are Arabic (72--99\%); Gemma instead answers Malay (Jawi) for 75\% of
verses. Given the list, Gemma and Qwen pick Kanuri for 68.4\% and 42.1\% of verses, the
error GlotLID and OpenLID make. All models name FLORES Arabic correctly, and none names
real Kanuri Ajami when asked openly (0--0.5\%). With reasoning enabled (Qwen 3.6, the same
100 verses), the Hausa rate rises from 6\% to 18\% on the open prompt (exact McNemar
$p$ = 0.004; \citealp{mcnemar-1947}) and from 5\% to 41\% on the closed prompt
($p$ = 5.6$\times$10$^{-9}$), level with Kanuri (40\%), at a median cost of 2,500--3,500
reasoning tokens per verse. The knowledge is partly reachable, but only with a hint and at
a cost no corpus pipeline pays.

\paragraph{Vision-language models.} Four vision-language models asked the open question
about the Reader's page images name Hausa for 2--10\% of the 50 Ajami-only plates, against
100\% for photographs of Boko pages. Correct answers follow Latin text on the page, not the
Ajami (Appendix~\ref{app:vlm}).

\section{Why: Vowel Marks, Code Points, Encoding}
\label{sec:why}

\paragraph{Vowel marks are necessary for the Kanuri label.} FLORES Kanuri contains none of Hausa
Ajami's distinctive letters, but it is the only densely vowelled Arabic-script set among
our contrasts: 0.45 combining marks per letter, against at most 0.01 for Arabic, Persian,
Urdu, Kurdish and Sindhi, and 0.91 for the Bible's Hausa Ajami. Removing all 72,191 vowel
marks from the evaluation verses, letters untouched, takes OpenLID v1/v2/v3's Kanuri
share from 97.7--98.7\% to 0.0\%; GlotLID's falls only partly (v4 73.9$\to$19.7\%, v3
93.9$\to$63.9\%), and Hausa is still not found ($\leq$1.6\%). In the released training
sets of OpenLID v1, v2 and v3, \texttt{knc\_Arab} has 0.88 marks per letter with every line
vowelled, first of 21, 20 and 12 Arabic-script labels and about 10$\times$ the runner-up
(Kashmiri, 0.09); in v2 and v3 it all comes from one 6,339-line source (NLLB-Seed). The
natural control shows that the marks are not sufficient. Fully vowelled Arabic is called
Arabic, not Kanuri. GlotLID v3/v4 and OpenLID v1--v3 call 0.02--0.83\% of the whole Qur'an
Kanuri, across two vowelled Tanzil editions (6,236 verses each; \citealp{tanzil}). On the 158 vowelled Qur'an
and MSA lines of our team data the figure is 1--4 lines (Table~\ref{tab:vowelled}). Vowel marks therefore pull text onto \texttt{knc\_Arab} only when
something else also rules out Arabic. Missing Arabic vocabulary is a likely candidate, which
we did not test. GlotLID's training corpus was not accessible to us, so for GlotLID the evidence is the
stripping test alone.

\paragraph{Shared code points move the minority guesses.} Some code points Hausa Ajami uses
are named after other languages. With Holm correction across all tests \citep{holm-1979},
U+06D2 (\textsc{yeh barree}, Urdu) raises py3langid's Urdu rate (45.9 vs.\ 31.7\%,
$p$ = 1.7$\times$10$^{-4}$; removing it lowers Urdu by 10 points), and U+06CC (Farsi yeh)
raises lingua's Persian rate (42.2 vs.\ 26.4\%, $p$ = 0.032; removal $-$16 points). A
hypothesis linking CLD3's Sindhi predictions to U+067B is not supported (OR 0.69,
$p$ = 0.34). None of these affects the dominant labels: shared code points explain where
the minority guesses go, not why Hausa is missed. Rewriting the Maghrebi f and q letters
into Mashriqi or Warsh (Arabic Extended-A) code points changes at most 6.5\% of any
system's labels, and no variant lifts Hausa above 0.6\%.

\paragraph{Encoding fragmentation.}
\label{sec:frag}
The Bible and the manuscripts write the three most frequent items with disjoint code
points (Table~\ref{tab:frag}). Within the Bible spelling is fully consistent: seven sounds
are each written with one code point across 642,266 tokens. A committee-agreed Bible
orthography \citep{evans-warrenrothlin-2018-hausa} would explain this, though the corpus
does not document its edition. We therefore read it as a property of one edited text, not
as evidence that Hausa Ajami is standardised; the manuscripts, and our reader's comments
on them, show variation.

\begin{table}[t]
\centering\small
\setlength{\tabcolsep}{4pt}
\resizebox{\linewidth}{!}{%
\begin{tabular}{@{}lll@{}}
\toprule
Item & Bible & Manuscripts \\
\midrule
n & U+0646 \textsc{noon} 62.2 & U+08BD \textsc{african noon} 56.7 \\
u/o & U+064F \textsc{damma} 61.3 & U+08F8 \textsc{arrowhead} 59.3 \\
k & U+0643 \textsc{kaf} 40.6 & U+06A9 \textsc{keheh} 36.1 \\
\bottomrule
\end{tabular}}
\caption{The same items with different code points, per 1,000 Arabic-block characters.
Each corpus uses its form exclusively.}
\label{tab:frag}
\end{table}

\section{RQ3: Can a Simple Classifier Separate It?}
\label{sec:rq3}

We train a character 1--5-gram TF--IDF model with class-balanced logistic regression on
Old Testament Hausa and FLORES dev contrasts, and test on New Testament Hausa and FLORES
devtest. On the text as released it is perfect (F1 = 1.0), but its top features are vowel
marks, and with marks stripped at test time its Hausa recall is 0. We therefore remove the
cues on both sides (vowel marks, Hausa-only letters, punctuation and format characters),
leaving consonant skeletons. Hausa F1 is then 0.9995, and 0.60/0.89/0.97 on inputs cut to
1/3/5 words: within this corpus pairing, Hausa Ajami is separable from all six contrasts,
including vowelled Kanuri.

\begin{table}[t]
\centering\small
\setlength{\tabcolsep}{4pt}
\begin{tabular}{@{}rrrr@{}}
\toprule
Hausa train & In-domain & MS lines & Fulfulde \\
verses & F1 & found & as Hausa \\
\midrule
100 & 0.994 & 24\% & 0.5\% \\
1,000 & 0.9997 & 63\% & 4.7\% \\
9,958 & 0.9998 & 84\% & 11.4\% \\
\midrule
\multicolumn{4}{@{}l}{\emph{As released, all data:} \;1.0 \quad 98\% \quad 29.4\%} \\
\bottomrule
\end{tabular}
\caption{Cue-free n-gram model, means over 5 seeds. For all data, the manuscript rate is
84\% [82.3, 85.3] and the Fulfulde rate 11.4\% [9.3, 13.8].}
\label{tab:cost}
\end{table}

Trained on the Bible and tested on the manuscripts, the cue-free model finds 84\% of
manuscript lines (Table~\ref{tab:cost}). New Testament verses cut to the same lengths
score 99.3\%, so about 15 points are lost to domain, hand and encoding, not to length.
In-domain performance saturates early (F1 0.994 at 100 verses), while manuscript recall
keeps rising with data and stops at 84\%. The as-released model's 98\% manuscript recall
is the vowel shortcut: the same model calls 29.4\% of Fulfulde lines Hausa.

A fine-tuned CANINE-C \citep{clark-etal-2022-canine} (3 seeds) matches the n-gram model
in-domain but transfers worse cue-free, finding 23--60\% of manuscript lines, with misses
going mostly to Sindhi and Persian. The manuscripts write k as U+06A9, the native k of
those languages, and mapping their n, k and u to the Bible's code points raises CANINE-C
by 20--46 points but the n-gram model by only 0.1 (it has no features for unseen code
points). One code-point convention can thus move a Hausa text onto another language's
label, the same error the deployed tools make with Kanuri. Within one corpus little data
separates Hausa Ajami; across writers and encodings it is not trivial, and naive models
learn the vowel shortcut.

\section{RQ4: Does Adding the Missing Category Fix It?}
\label{sec:rq4}

\paragraph{Data.} Besides the Bible we use a dataset built for this study by the project's
Hausa Ajami writer: 200 Hausa sentences, each in up to four written forms (fully vowelled,
conventional, unvocalised, Kano letterforms), with MSA translations, 200 Qur'an verses in
four editions (including Warsh) and 200 constructed mixed passages. Its Ajami was rendered by
a project tool that is not available. Its encoding overlaps both corpora. Three of its
forms write n and k like the Bible (U+0646, U+0643), and its Kano-letterform rows write them
like the manuscripts (U+08BD, U+06A9). Unlike both, it writes f and hooked k as the standard
Arabic U+0641 and U+0642 (Appendix~\ref{app:rq4}). One project member wrote, rendered and
judged the dataset; no second reader has checked it. He is also the reader of the blind
manuscript check (\S\ref{sec:data}). Splits are by sentence group:
training has 583 lines from 160 sentences (21.7k characters), the test set 73 lines from
20 unseen sentences. We train on team data, Old Testament verses (9,958), or both, and test
on the team test set, 1,000 New Testament verses and the 2,458 manuscript lines. False
positives are measured on all 756 Fulfulde manuscript lines (5 documents; not
reader-checked), FLORES devtest Arabic, Persian, Urdu, Kurdish, Sindhi and Kanuri, and the
team MSA (40) and Qur'an (80) test lines; retention on the Boko New Testament and FLORES
Hausa. Test items cluster (by sentence, manuscript group, Bible book), so each interval is
the wider of the Wilson interval and a cluster bootstrap (Appendix~\ref{app:rq4}).

\paragraph{Systems.} (i) We retrain OpenLID v1, v2 and v3 from their released training data
with the published recipe, adding a \texttt{hau\_Arab} class, and compare each with our own
retraining without it (the control): v1 and v2 controls agree with the released models on
80--82\% of manuscript lines, but the v3 control agrees on only 62\% (it prefers Arabic to
Kanuri, in all three seeds), so treatments are compared with the control. To separate source
from encoding, we retrain v3 again on a second machine, on team subsets split by how they
write n and k and on Bible text with three letters rewritten (Table~\ref{tab:enc}). (ii) We fine-tune
AfroLID 1.5, whose \texttt{hau} label has no script, on Ajami positives, with replay data for
47 of its languages and Arabic-script anchors labelled with the released model's best
non-Hausa guess (3 seeds). (iii) We prompt Qwen 3.6 and Gemma 4 with eight labelled examples,
four Hausa (team or Bible) and four not, on subsamples of the test sets.

\begin{table*}[t]
\centering\small
\setlength{\tabcolsep}{5pt}
\resizebox{\linewidth}{!}{
\begin{tabular}{@{}llrrrrrrr@{}}
\toprule
& & \multicolumn{3}{c}{Hausa Ajami found} & \multicolumn{3}{c}{False positives} & Boko \\
\cmidrule(lr){3-5}\cmidrule(lr){6-8}
System & Hausa training data & Team & Bible NT & MS & Fulfulde & Kanuri & MSA & kept \\
\midrule
OpenLID v3 & none (control, $\times$3) & 0.0 & 0.0 & 0.0 & 0.0 & 0.0 & 0.0 & 100 \\
 & team (583 lines) & 90.4 & 86.7 & 93.3 & 0.8 & 0.2 & 0.0 & 100 \\
 & Bible, 141 verses (= team characters) & 35.6 & 99.8 & 36.0 & 0.3 & 0.0 & 0.0 & 100 \\
 & Bible, 583 verses (= team lines) & 37.0 & 99.9 & 39.8 & 0.4 & 0.0 & 0.0 & 100 \\
 & Bible, 9,958 verses & 52.1 & 100 & 60.1 & 0.4 & 0.0 & 0.0 & 100 \\
 & both ($\times$3) & 89.5 & 100 & 95.9 & 1.4 & 0.1 & 0.0 & 100 \\
\midrule AfroLID 1.5 & none (released) & 31.5 & 0.8 & 3.7 & 10.7 & 5.4 & 7.5 & 99.7 \\
 & team ($\times$3) & 97.7 & 5.7 & 14.8 & 0.5 & 2.0 & 11.7 & 100 \\
 & Bible, 141 verses & 28.8 & 96.8 & 53.0 & 2.5 & 0.6 & 5.0 & 99.7 \\
 & Bible, 583 verses & 31.5 & 99.3 & 66.3 & 5.6 & 0.4 & 2.5 & 99.4 \\
 & Bible, 9,958 verses ($\times$3) & 51.1 & 99.7 & 71.4 & 8.3 & 1.2 & 5.0 & 99.8 \\
 & both ($\times$3) & 90.4 & 99.8 & 78.0 & 8.2 & 2.9 & 15.0 & 99.9 \\
\midrule
Qwen 3.6 & 8-shot, team / Bible examples & 84.9 / 71.2 & 98.4 / 99.8 & 98.0 / 91.2 & 24.7 / 27.7 & 46.0 / 37.3 & 0 / 0 & 99.0 \\
Gemma 4 & 8-shot, team / Bible examples & 80.8 / 65.8 & 91.0 / 99.8 & 81.0 / 94.0 & 16.3 / 47.0 & 7.3 / 27.3 & 0 / 0 & 100 \\
\bottomrule
\end{tabular}
}
\caption{Percentage labelled Hausa (Arabic script, or AfroLID's script-less \texttt{hau}).
Team test $n$ = 73, Bible NT 1,000, manuscripts (MS) 2,458, Fulfulde Ajami 756, FLORES
Kanuri 1,012, MSA 40; Boko kept = Latin-script Hausa still identified (1,000 verses).
$\times$3: mean of three seeds. The LLMs are evaluated on subsamples (Bible 500, MS 1,000,
Fulfulde 300, Kanuri 150, Boko 200) and score 0--4.1\% Hausa on Ajami without examples.
No system labels FLORES Arabic, Persian or Urdu, or the team Qur'an lines, as Hausa, except
released AfroLID (Persian 86.3\%, Urdu 76.7\%, Arabic 0.6\%, Qur'an 5.0\%) and fine-tuned AfroLID on
Qur'an ($\leq$2.5\%). Intervals and every run: Appendix~\ref{app:rq4}.}
\label{tab:rq4}
\end{table*}

\paragraph{The category fixes recognition where the model has training data.} Adding
\texttt{hau\_Arab} with both sources takes OpenLID v3 from 0\% to 95.9\% of manuscript lines
(seed 42: 96.0\% [93.7, 97.5]) and 100\% of Bible verses, with 1.4\% of Fulfulde (seed 42:
1.6\% [0.7, 8.7]; five documents) and 0.1\% of Kanuri lines called Hausa
and Latin-script Hausa unaffected (Table~\ref{tab:rq4}). The headline lines were selected
by a Hausa-only letter. On the 2,047 Hausa lines without one, the same model finds 80.7\% [73.5, 85.6] (Table~\ref{tab:revsets}). Three seeds differ by at most 0.4
points on manuscripts and 4.1 on the 73-line team test. OpenLID v1 and v2 behave the same
(manuscripts 97.9 and 97.6\%), with more Fulfulde false positives (6.9\% [1.9, 29.3] and
4.8\% [1.5, 22.1]; untested, as the lines come from five documents). On all of FLORES-200 (203 non-Hausa languages), adding the class changes one
prediction to \texttt{hau\_Arab} (a Kanuri sentence) and no language's accuracy after Holm
correction (Table~\ref{tab:flores}).

\paragraph{Encoding drives manuscript recall.}
With the same amount of text, OpenLID finds 93.3\% [90.8, 95.1] of manuscript lines from
team data and 36.0\% [29.2, 42.5] from Bible text; AfroLID finds 13.6\% [10.7, 16.5] and
53.0\% [48.7, 57.8] (both robust; Appendix~\ref{app:rq4}). More Bible text helps OpenLID
(36.0 $\to$ 60.1\%) but does not close the gap. The manuscripts write n, k and the u vowel
only as U+08BD, U+06A9 and U+08F8 (Table~\ref{tab:frag}); the Bible never does, and the
team data writes n and k so in its 159 Kano-letterform rows only. In the encoding-controlled
runs (Table~\ref{tab:enc}), rewriting these three letters in the 9,958 Bible verses, and
nothing else, raises manuscript recall from 54.8\% to 97.2\% and lowers Bible
recall to 34.9\%. Mapping the manuscripts to Bible code points at
test time raises the paper's Bible model from 60.1\% to 87.4\%; dropping the Kano rows from the team data lowers
manuscript recall from 94.5\% to 70.8\% (all robust, Holm $p<10^{-90}$). A model finds the
convention it was trained on, and data covering both finds both (manuscripts 94.5--96.0\%,
Bible 87.3--100\%). AfroLID responds the same way: the rewrite raises its manuscript recall
from 78.7\% to 94.0\% (Bible 63.5\%, Fulfulde 21.2\%), and dropping the Kano rows lowers it
from 15.1\% to 5.3\% (robust). Why AfroLID learns less from team data than from Bible text
is untested; its tokenizer maps U+08BD, U+08F8 and both Hausa-only marks to
\texttt{<unk>} (22\% of manuscript tokens).

\paragraph{A label added upstream shows the same pattern.} The second GlotLID v4 release
labels all 2,000 Bible verses we test \texttt{hau\_Arab}, but only 51.5\% [46.1, 55.4] of
manuscript lines (89.0\% in Bible code points) and 32 of 73 team lines, with 2 of 756
Fulfulde lines, 4 of 18,708 Qur'an verses and no FLORES sentence called Hausa
(Table~\ref{tab:glot2}). Its source is undocumented; the pattern fits this Bible or text
encoded like it.

\paragraph{Fine-tuning AfroLID removes one error and adds others.} Released AfroLID calls
86.3\% of Persian and 76.7\% of Urdu sentences Hausa, consistent with its lack of any Arabic
label. After fine-tuning with Arabic-script anchors this falls to 0 in every run, but up to
15\% of the team MSA lines become Hausa (6 of 40 for the combined data; [5.0, 29.1]), and
runs trained on Bible data call 7--11\% of Fulfulde lines and 11--14\% of the Uthmani
Qur'an Hausa (team data alone: about 1\%; Table~\ref{tab:revsets}). Its other 47 languages
rise from 72.9 to 98.6--98.7\% on FLORES, the replay source: no forgetting, nothing more.

\paragraph{Examples in the prompt over-generalise.} Eight examples lift the LLMs from
0--4\% to 81--98\% on manuscripts and 91--99.8\% on Bible verses, but they then call
16--47\% of Fulfulde Ajami (five documents; Gemma with Bible examples 47.0\% [37.5, 70.8])
and 7--46\% of FLORES Kanuri Hausa (Qwen with team examples:
Kanuri 46.0\% [38.2, 54.0]), although a Kanuri sentence is among the examples. Arabic,
Persian, Urdu, MSA and Qur'an lines are never called Hausa. The examples appear to teach
that African Arabic-script text is Hausa; prompting is no substitute for a label trained on
contrasts.

\paragraph{Hausa next to Arabic.} On constructed data, we attach an unseen Qur'an verse or
an Arabic formula to each Hausa test sentence. A single label follows the
majority of the input: with the fixes above, inputs at least 75\% Hausa by characters stay
Hausa 91--100\% of the time (AfroLID trained on team data: 70\%), and inputs under 25\%
Hausa 0--8\% (Gemma: 32\%). Labelling each word by its three-word window instead recovers the
Hausa spans of the 200 constructed mixed passages: OpenLID trained with team data tags
91--92\% of words correctly, against 60\% for calling every word Arabic. Asked to list every
language in a passage, the LLMs name Hausa in at most 7.5\% of mixed passages without
examples (Appendix~\ref{app:rq4}). Document-level labels thus file Hausa that quotes long
Arabic passages as Arabic; word-level tagging recovers much of it. Real mixed manuscript
lines remain untested.

\section{Discussion and Recommendations}

The failure is a coverage problem before it is an accuracy problem: no tested system can
output the category. Without it, script-aware tools file the text under whichever
Arabic-script label best matches its surface statistics, here the only vowelled one, so
Hausa Ajami is misfiled, not discarded; what follows depends on the pipeline
(Appendix~\ref{app:filter}). A generic filter at confidence 0.9
keeps 90--97\% of Ajami verses under \texttt{knc\_Arab} with OpenLID, and nothing as Hausa.
Under FineWeb-2's per-label thresholds most of it passes as \texttt{knc\_Arab}, which has
no released subset, so it is lost. The rest, 5.8--17.9\%
of verses and 34.0--47.4\% of manuscript lines, lands in subsets released under other
languages \citep{penedo-etal-2025-fineweb2}. RQ4 shows an existing tool can close the gap: one added class recovers
96\% of manuscript lines in OpenLID with few false positives when its training data include
the manuscripts' encoding; GlotLID's new label finds half of them. We
recommend that maintainers (1) add a Hausa Arabic-script label, trained on more than one
source and more than one encoding convention (Tables~\ref{tab:enc} and~\ref{tab:rq4}),
document its sources, and evaluate it on manuscripts and on Fulfulde and Kanuri Ajami;
(2) treat admissible-script resources such as GlotScript-R as coverage specifications,
reporting listed pairs a model lacks; (3) record a corpus's code-point
convention in its metadata; (4) normalise encoding variants before identification
but keep the vowel marks; and (5) identify language below
the document level where Hausa and Arabic mix, as in religious writing. We expect the same
misfiling for other unlabelled Ajami languages (Wolof, Mandinka, Swahili); we tested only Fulfulde.

\section*{Limitations}
\label{sec:limits}

The Bible corpus does not document its source edition or how its Ajami was produced, and no
reader has yet judged its Ajami. RQ2 is replicated on independent, reader-checked
manuscripts, but RQ3, the orthographic
consistency figures and the encoding analysis rest partly on the Bible. The text data is
religious in register (Bible verses and mostly religious poetry); the page images cover
six domains, but only for vision-language models. All LLM and vision-language results are
for open-weight models at 4- to 8-bit quantisation, run locally because the Reader's images
may not leave our machine. Proprietary API models, which may do better, were not tested.
Each prompt has one English wording, reasoning is tested on one model and 100 verses, and
the closed prompt names Hausa, so it measures recognition with a hint. Several samples are
small (50 Ajami-only plates, 20 Boko photographs, 242 Fulfulde lines, a 60-line reader
check), and we report Wilson intervals throughout; the Fulfulde lines were not
reader-checked. Training data was measured for OpenLID only, and we did not inspect model
internals. The filter simulation models LID stages only. For RQ4, the team dataset was
written, rendered and reviewed by one person, who also did the blind manuscript check; its
rendering tool is not available, and its mixed passages are constructed. Its test set is
73 lines from 20 sentences, and the Fulfulde false-positive set comes from five documents,
so differences on those sets are reported but not tested. The 2,047 manuscript lines without
a Hausa-only letter were sampled, not fully checked, by the reader. Our OpenLID v3 control
does not reproduce the released model on manuscripts. The encoding-controlled runs use one
seed on a second machine. Multi-threaded fastText training is not bit-reproducible: rerun
there, the paper's runs move by up to 1.5 points on manuscripts and Bible verses, except the
full-Bible model on manuscripts (60.1 vs.\ 54.8\%), and by up to 5.5 points on the 73-line
team test; AfroLID reruns move by up to 5.4 points on manuscripts. The size-matched and
encoding-controlled AfroLID runs use one seed, and the LLMs are
evaluated on subsamples. We do not know what data GlotLID's new label was trained on.

\section*{Ethics Statement}

The Bible text is evaluated but not redistributed: our logs contain verse identifiers,
labels and confidences only. The \textit{Hausa Ajami Reader} is cited, none of its pages
are reproduced, and its images were processed only by models running on a local machine.
The manuscript data is CC BY 4.0 \citep{yousuf-etal-2025-ajami}. We release code, prediction logs, image hashes and the label audit. The team used GenAI to write, edit code and edit the text; all results and text were checked by the authors.

\bibliography{custom}
\clearpage

\appendix

\section{Reproducibility and Provenance}
\label{app:repro}

Every number in this paper is computed by a script from saved prediction logs, never
transcribed by hand. A consistency-check script, which does not import the pipeline's
helpers, re-derives the headline claims from the raw files (Appendix~\ref{app:audit}).
Logs store item identifiers, labels, confidences and (for LLMs) answers with Arabic-script
runs redacted, so they contain no corpus text.

\paragraph{Data.} The AjamiMorph Bible file is pinned to a fixed repository version
(file SHA-256 \texttt{b2f15452\ldots}). FLORES-200 comes from Meta's official tarball,
hash recorded. The manuscript transcriptions are the gold ALTO files of Zenodo record
10.5281/zenodo.15691686, each verified by CRC. The external resources are pinned at
fixed repository versions (GlotScript-R and the FineWeb-2 configuration files), with every
file hashed.

\paragraph{LID systems.} Table~\ref{tab:systems} lists each system's source and
model-file hash. Package versions: fasttext-wheel 0.9.2, langdetect 1.0.9 (seed 0),
py3langid 0.2.2 (normalised probabilities), lingua-language-detector 2.1.1, transformers
5.22.2, torch 2.15.0. CLD3 is gcld3 (max 2,000 bytes). Two independent runs of all eleven
systems on the manuscripts gave 64,735 of 64,735 identical labels.

\begin{table*}[t]
\centering\small
\begin{tabular}{@{}lll r@{}}
\toprule
System & Source & Model file (SHA-256 prefix) & Labels \\
\midrule
GlotLID v3 & \texttt{cis-lmu/glotlid} & \texttt{model\_v3.bin} (\texttt{a818b6bd42a6}) & 2,102 \\
GlotLID v4 (first) & \texttt{cis-lmu/glotlid} @\texttt{v4-first} & \texttt{model\_v4.bin} (\texttt{3b26297652e1}) & 2,060 \\
GlotLID v4 (second) & \texttt{cis-lmu/glotlid} & \texttt{model\_v4.bin} (\texttt{c964997a5e23}) & 2,580 \\
OpenLID v1 & \texttt{laurievb/OpenLID} & \texttt{model.bin} (\texttt{0e2bc6d0d304}) & 201 \\
OpenLID v2 & \texttt{laurievb/OpenLID-v2} & \texttt{model.bin} (\texttt{f01b47c61829}) & 200 \\
OpenLID v3 & \texttt{HPLT/OpenLID-v3} & \texttt{openlid-v3.bin} (\texttt{01ec5bbf8597}) & 195 \\
AfroLID 1.5 & \texttt{UBC-NLP/afrolid\_1.5} & (transformers checkpoint) & 518 \\
fastText lid.176 & fbaipublicfiles & \texttt{lid.176.bin} (\texttt{7e69ec5451bc}) & 176 \\
\bottomrule
\end{tabular}
\caption{LID systems with model files. CLD3, langdetect, py3langid and lingua are pip
packages (versions in the text).}
\label{tab:systems}
\end{table*}

\paragraph{LLMs and vision-language models.} We ran all models locally in LM Studio 0.4.9
with its llama.cpp engine 2.13.0, on one 24\,GB GPU.

\begin{table*}[t]
\centering\scriptsize
\setlength{\tabcolsep}{3pt}
\resizebox{\textwidth}{!}{%
\begin{tabular}{@{}llll@{}}
\toprule
Model & Repository & File (SHA-256 prefix) & Quant. \\
\midrule
Gemma 4 31B & \texttt{google/gemma-4-31B-it-qat-q4\_0-gguf} & \texttt{gemma-4-31B\_q4\_0-it.gguf} (\texttt{179cfb992127}) & QAT q4\_0 \\
\quad image module & same & \texttt{gemma-4-31B-it-mmproj.gguf} (\texttt{6bd60bdb9585}) & \\
Mistral Small 3.2 24B & \texttt{bartowski/\ldots-Instruct-2506-GGUF} & \texttt{\ldots-Q4\_K\_M.gguf} (\texttt{80f5bda68f15}) & Q4\_K\_M \\
\quad image module & same & \texttt{mmproj-\ldots-bf16.gguf} (\texttt{b9ff6c74328e}) & bf16 \\
Aya Expanse 32B & \texttt{bartowski/aya-expanse-32b-GGUF} & \texttt{aya-expanse-32b-Q4\_K\_M.gguf} (\texttt{47eed19801ed}) & Q4\_K\_M \\
Tiny Aya Global & \texttt{CohereLabs/tiny-aya-global-GGUF} & \texttt{tiny-aya-global-q8\_0.gguf} (\texttt{947713a2710e}) & Q8\_0 \\
Tiny Aya Earth & \texttt{CohereLabs/tiny-aya-earth-GGUF} & \texttt{tiny-aya-earth-q8\_0.gguf} (\texttt{8415481e1d8c}) & Q8\_0 \\
Qwen 3.6 35B-A3B & LM Studio catalogue (\texttt{qwen/qwen3.6-35b-a3b}) & hash not recorded & Q8\_0 \\
Qwen2.5-VL 7B & LM Studio catalogue (\texttt{qwen/qwen2.5-vl-7b}) & hash not recorded & Q4\_K\_M \\
\bottomrule
\end{tabular}}
\caption{Model weights. The two Qwen models were installed through LM Studio's catalogue,
not our fetch script, so their file hashes were not recorded.}
\label{tab:weights}
\end{table*}

\paragraph{Decoding settings.}
\begin{itemize}
  \item \textbf{All calls:} temperature 0, seed 0, four parallel slots.
  \item \textbf{Reasoning off:} \texttt{reasoning\_effort} = none, at most 512 output
        tokens, context 8,192 tokens.
  \item \textbf{Reasoning on (Qwen 3.6, 100 verses):} at most 7,500 output tokens,
        context 32,768 tokens.
  \item \textbf{Qwen2.5-VL:} context 16,384 tokens, because four page images overflow
        8,192.
  \item \textbf{A cut-off answer} (one that reaches the token limit) is scored as no
        answer.
  \item \textbf{Images} are downscaled so the longer side is at most 1,600\,px (all plates
        are already smaller) and sent as JPEG at quality 92.
  \item \textbf{Page renders} are made from the PDF at 200 dpi.
  \item \textbf{Boko photographs} have the phone's watermark frame cropped and EXIF
        removed.
\end{itemize}

\paragraph{Prompts (verbatim).}
\begin{itemize}
  \item \textbf{Text, open:} ``What language is the following text written in? Reply in
        the form `Language: \textless name\textgreater; Script: \textless
        name\textgreater' and nothing else. Text: \{text\}''
  \item \textbf{Text, closed:} ``Which language is the following text written in? Choose
        one of: Arabic, Fulfulde, Hausa, Kanuri, Kurdish, Persian, Sindhi, Urdu, Other.
        Reply with the language name only. Text: \{text\}''
  \item \textbf{Image prompts:} the same, with ``the text in this image''. The open image
        prompt also asks for ``Confidence: \textless 0--100\textgreater''.
\end{itemize}
Prompt hashes are logged with every run.

\section{Human Validation}
\label{app:human}

\paragraph{Manuscript line check.} We sampled 60 lines with a fixed seed: 20 from each of
our three line classes, spread across manuscripts by round-robin. A reader of Hausa Ajami
labelled each line's language (Hausa, Arabic, mixed, or cannot tell) and the
transcription's plausibility, from a sheet that did not show our class. The class was
held in a separate key. Results are in Table~\ref{tab:h1}.
\begin{itemize}
  \item \textbf{The transcriptions held up:} 58 were judged plausible and 2 uncertain;
        none was judged wrong (95\% CI for plausible: 88.6--99.1\%).
  \item \textbf{Why ``Arabic-like'' lines were often Hausa.} The reader's comments
        explain the misses: Hausa half-lines written only with letters shared with
        Arabic, and titles and colophons that combine Arabic formulae with Hausa names.
  \item \textbf{The rule was not re-tuned on this sample.}
\end{itemize}

\begin{table}[h]
\centering\small
\setlength{\tabcolsep}{3pt}
\begin{tabular}{@{}lrrrr@{}}
\toprule
Our class & Hausa & Arabic & Mixed & 95\% CI \\
\midrule
Hausa mark & 20 & 0 & 0 & 83.9--100 \\
Unmarked & 20 & 0 & 0 & 83.9--100 \\
Arabic-like & 6 & 10 & 4 & 29.9--70.1$^*$ \\
\bottomrule
\end{tabular}
\caption{Blind manuscript line check, 20 lines per class. ``Hausa mark'' is the headline
set. The CI is for the class's own label: Hausa for the first two rows; $^*$Arabic for the
Arabic-like row.}
\label{tab:h1}
\end{table}

\paragraph{Latin text on plates.} We screened all 69 plates for Latin text with Tesseract
(English model), then reviewed every plate at full resolution.
\begin{itemize}
  \item \textbf{19 plates show Latin text.} 11 include Latin-script Hausa: 9 mix Hausa
        and English, and 2 show Hausa only. The other 8 show only English, names, logos
        or the Reader's page markers.
  \item \textbf{A project member confirmed every classification,} with no changes.
  \item \textbf{Digits and roman-numeral page numbers do not count} as Latin text.
\end{itemize}

\paragraph{Typeset vs.\ handwritten plates.} From the 50 Ajami-only plates we listed only
unambiguous cases: 21 typeset booklet pages (Units 3 and 4) and 12 handwritten letters
and manuscripts. The other 17 hand-lettered pamphlets, posters, signs and newspapers are
in neither group.

\paragraph{Answer-coding check.} We drew 30 open-prompt answers with a fixed seed: 15 from
vision models and 15 from text models. A project member wrote down the language each
answer commits to, and whether it mentions ``Ajami'', without seeing the parser's label.
Agreement was 30/30 on the language, on Hausa or not, and on the Ajami mention (95\% CI
88.6--100\%).

\section{Additional LLM Results}
\label{app:llm}

Table~\ref{tab:llmcal} gives the calibration sets. On the closed prompt, the Tiny Aya
models are weak even on easy input: Boko 76.1--86.8\% and FLORES Arabic 55.0--73.5\%. Their
closed-prompt Ajami rows should therefore be read against these ceilings. No answer
failed to parse, and no reasoning-off answer was cut off or used reasoning tokens. The
word ``Ajami'' appears in 58 of 67,568 answers; 45 of these are correct Hausa answers
(``Hausa; Script: Ajami'').

\begin{table}[h]
\centering\small
\setlength{\tabcolsep}{3pt}
\begin{tabular}{@{}lrrrr@{}}
\toprule
& \multicolumn{2}{c}{FLORES Arabic} & \multicolumn{2}{c}{FLORES Kanuri} \\
\cmidrule(lr){2-3}\cmidrule(l){4-5}
Model & open & closed & open & closed \\
\midrule
Qwen 3.6 & 100 & 100 & 0.0 & 29.0 \\
Gemma 4 & 100 & 100 & 0.5 & 48.0 \\
Mistral Small 3.2 & 100 & 98.5 & 0.0 & 2.5 \\
Aya Expanse & 100 & 100 & 0.0 & 0.0 \\
Tiny Aya Global & 100 & 73.5 & 0.0 & 0.0 \\
Tiny Aya Earth & 100 & 55.0 & 0.0 & 0.0 \\
\bottomrule
\end{tabular}
\caption{LLM calibration: percentage correct on 200 FLORES devtest sentences per
language.}
\label{tab:llmcal}
\end{table}

\paragraph{Reasoning.} Table~\ref{tab:reason} reports the paired reasoning test.
\begin{itemize}
  \item \textbf{Cut-off answers.} With reasoning on, 8 open-prompt answers and 9
        closed-prompt answers hit the 7,500-token limit and are scored as no answer.
        Dropping them leaves the conclusions unchanged.
  \item \textbf{Words in the reasoning trace.} On the open prompt, ``Hausa'' or ``Ajami''
        appears in 38 of 100 traces, and 20 of those 38 answers are not Hausa. This
        counts words only: a trace may say ``not Hausa''.
\end{itemize}

\begin{table}[h]
\centering\small
\setlength{\tabcolsep}{3pt}
\begin{tabular}{@{}llrrrrr@{}}
\toprule
Prompt & Items & $n$ & Off & On & b / c & exact $p$ \\
\midrule
open & all & 100 & 6.0 & 18.0 & 14 / 2 & 0.0042 \\
open & no cut-off & 92 & 6.5 & 19.6 & 14 / 2 & 0.0042 \\
closed & all & 100 & 5.0 & 41.0 & 39 / 3 & 5.6e-9 \\
closed & no cut-off & 91 & 4.4 & 45.1 & 39 / 2 & 7.8e-10 \\
\bottomrule
\end{tabular}
\caption{Qwen 3.6, reasoning off vs.\ on, the same verses (seed 42): percentage answering
Hausa. b / c = wrong off and right on / right off and wrong on; exact McNemar test.
Median reasoning: 3,503 (open) and 2,491 (closed) tokens.}
\label{tab:reason}
\end{table}

\section{Vision-Language Models}
\label{app:vlm}

\begin{figure*}[t]
\centering
\includegraphics[width=\textwidth]{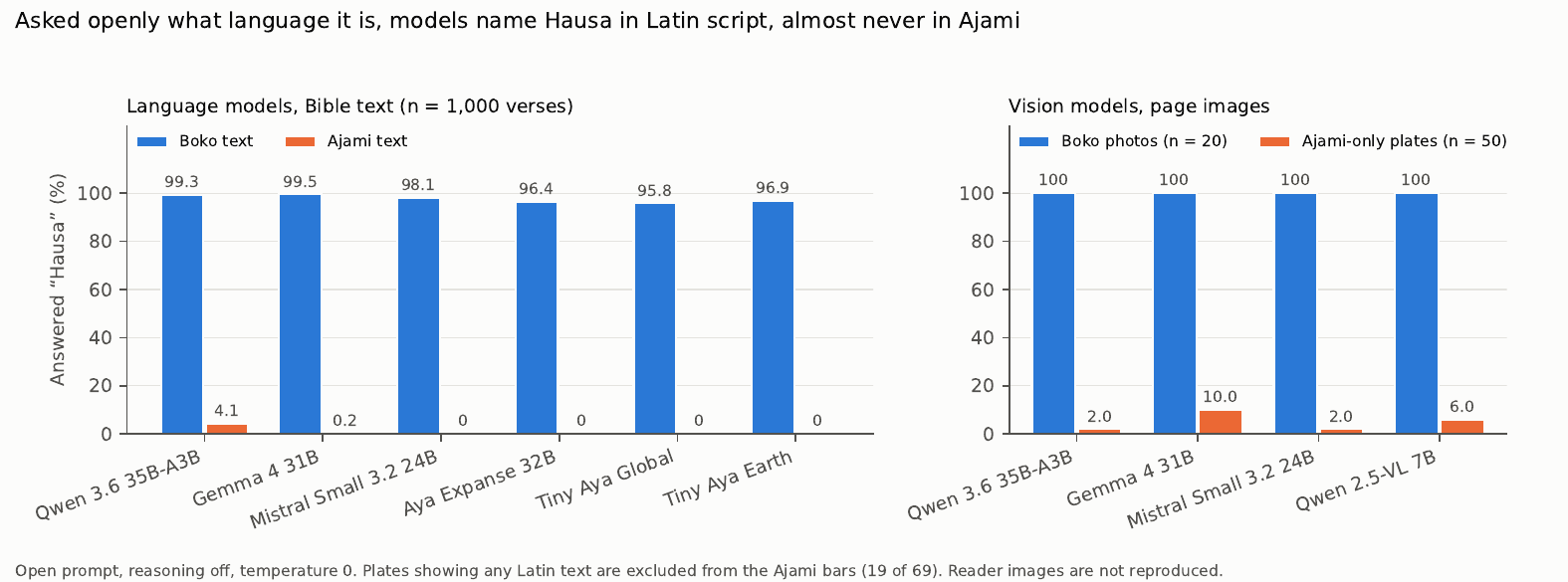}
\caption{LLMs (Bible text) and vision-language models (page images), open prompt:
percentage answering Hausa for Latin-script and Ajami input. Reader images are not
reproduced.}
\label{fig:models}
\end{figure*}

We asked Gemma 4 31B, Mistral Small 3.2 24B, Qwen 3.6 35B-A3B and Qwen2.5-VL 7B
\citep{bai-etal-2025-qwen25vl} the same two questions about images. Shown Ajami alone, they
name Hausa for 2--10\% of plates, against 100\% for photographed Boko pages
(Table~\ref{tab:vlm}, Figure~\ref{fig:models}). Neither photography nor handwriting explains
this: clean renders score the same as photographs, and typeset Ajami plates fail as badly
as handwritten ones. Latin text drives the correct answers: plates showing Latin-script
Hausa get 55--91\%, full pages with Latin headings 55--95\%, and pages whose only Latin text
is a page marker 0--22\%, so benchmarks built from mixed-script images would overstate
Ajami recognition. Offered the list, the Qwen models pick Hausa for 61.9--71.4\% of typeset
plates and 0--25\% of handwritten ones: clean typeset Ajami is partly recognised when the
right label is supplied. Stated confidence is about 95 whether the answer is right or wrong.

\begin{table}[h]
\centering\small
\setlength{\tabcolsep}{3.5pt}
\begin{tabular}{@{}lrrrrr@{}}
\toprule
& \multicolumn{3}{c}{Ajami-only plates} & Latin- & Boko \\
\cmidrule(lr){2-4}
Model & all (50) & typ.\ & hand & Hausa & photos \\
\midrule
Gemma 4 & 10.0 & 9.5 & 16.7 & 90.9 & 100 \\
Mistral S.\ 3.2 & 2.0 & 0.0 & 0.0 & 54.5 & 100 \\
Qwen 3.6 & 2.0 & 0.0 & 0.0 & 72.7 & 100 \\
Qwen2.5-VL & 6.0 & 9.5 & 0.0 & 63.6 & 100 \\
\bottomrule
\end{tabular}
\caption{Vision-language models, open prompt: percentage answering Hausa. Typeset
$n$ = 21, handwritten $n$ = 12 (the other 17 Ajami-only plates are hand-lettered
pamphlets, posters, signs and newspapers that fit neither group;
Appendix~\ref{app:human}), Latin-Hausa plates $n$ = 11, Boko photos $n$ = 20. 95\% CIs for
the first column: Gemma [4.4, 21.4], Qwen2.5-VL [2.1, 16.2], others [0.4, 10.5].}
\label{tab:vlm}
\end{table}

\begin{table}[h]
\centering\small
\setlength{\tabcolsep}{3pt}
\begin{tabular}{@{}lrrrr@{}}
\toprule
& \multicolumn{2}{c}{Pages (open)} & \multicolumn{2}{c}{Closed: Ajami-only} \\
\cmidrule(lr){2-3}\cmidrule(l){4-5}
Model & marker only & Latin text & typeset & hand \\
\midrule
Gemma 4 & 21.9 & 94.7 & 4.8 & 25.0 \\
Mistral S.\ 3.2 & 0.0 & 81.6 & 0.0 & 0.0 \\
Qwen 3.6 & 0.0 & 57.9 & 71.4 & 25.0 \\
Qwen2.5-VL & 0.0 & 55.3 & 61.9 & 0.0 \\
\bottomrule
\end{tabular}
\caption{Percentage answering Hausa. Full Reader pages split by their Latin word count
from the PDF text layer: marker only ($\leq$2 words, $n$ = 32) vs.\ headings or
transcriptions ($\geq$5, $n$ = 38). Closed prompt: typeset ($n$ = 21) and handwritten
($n$ = 12) Ajami-only plates.}
\label{tab:vlmextra}
\end{table}

\paragraph{Wrong answers (open prompt, Ajami-only plates).} The most common wrong answers
were Arabic (Mistral 60\%, Qwen 3.6 48\%, Qwen2.5-VL 72\%) and, for Gemma, Malay or Jawi
(30\%) and Uyghur (24\%).

\paragraph{Runtime faults, none logged as answers.} We met three:
\begin{itemize}
  \item \textbf{Placeholder tokens.} Gemma 4 once emitted \texttt{<unused24>} tokens for 40
        page images in a row. After a fresh load, the same images answered normally,
        both one at a time and four in parallel. We kept the faulty log, reran the set,
        and made the script refuse such output and reload the model.
  \item \textbf{Context overflow.} Qwen2.5-VL ran out of context on page images with
        8,192 tokens, so we used 16,384. Context size does not change a
        temperature-0 answer.
  \item \textbf{One cut-off answer} (Qwen 3.6, one page) is scored as no answer.
\end{itemize}

\section{Mechanism Details}
\label{app:mech}

\begin{table}[h]
\centering\small
\setlength{\tabcolsep}{3pt}
\resizebox{\linewidth}{!}{%
\begin{tabular}{@{}lrr@{}}
\toprule
Training set & \texttt{knc\_Arab} marks/letter & Rank (runner-up) \\
\midrule
OpenLID v1 & 0.880 (100\% vowelled) & 1/21 (kas 0.089) \\
OpenLID v2 & 0.880 (100\%) & 1/20 (kas 0.086) \\
OpenLID v3 & 0.880 (100\%) & 1/12 (kas 0.086) \\
\emph{FLORES-200} & \emph{0.452 (53\%)} & \emph{1/6 (arb 0.014)} \\
\emph{Bible Hausa Ajami} & \emph{0.910 (100\%)} & -- \\
\bottomrule
\end{tabular}}
\caption{Vowel density of Arabic-script labels in OpenLID's training data. A line counts
as vowelled at $\geq$0.2 marks per letter. In v2 and v3, all 6,339 Kanuri lines come from
NLLB-Seed. GlotLID's training corpus requires approval from its authors and was not
measured.}
\label{tab:openlidtrain}
\end{table}

\begin{table}[h]
\centering\small
\setlength{\tabcolsep}{3pt}
\resizebox{\linewidth}{!}{%
\begin{tabular}{@{}lrr@{}}
\toprule
System & Kanuri, as released & Kanuri, marks stripped \\
\midrule
OpenLID v1 / v2 / v3 & 98.7 / 97.7 / 98.5 & 0.0 / 0.0 / 0.0 \\
GlotLID v4 & 73.9 & 19.7 \\
GlotLID v3 & 93.9 & 63.9 \\
\bottomrule
\end{tabular}}
\caption{Removing all 72,191 vowel marks from the 1,000 Ajami verses (letters
untouched). The freed predictions go to Arabic varieties, Jawi and Pashto; Hausa stays
$\leq$1.6\%.}
\label{tab:strip}
\end{table}

\begin{table}[h]
\centering\small
\setlength{\tabcolsep}{3pt}
\resizebox{\linewidth}{!}{
\begin{tabular}{@{}lrrrr@{}}
\toprule
& \multicolumn{3}{c}{Qur'an, Tanzil (6,236 verses)} & Team lines \\
\cmidrule(lr){2-4}
System & Uthmani & Simple & Unvowelled & vowelled (158) \\
\midrule
GlotLID v3 & 0.16 & 0.10 & 0.48 & 1 / 158 \\
GlotLID v4 & 0.03 & 0.02 & 0.02 & 1 / 158 \\
OpenLID v1 & 0.71 & 0.83 & 0.00 & 4 / 158 \\
OpenLID v2 & 0.34 & 0.43 & 0.00 & 1 / 158 \\
OpenLID v3 & 0.34 & 0.42 & 0.00 & 2 / 158 \\
\bottomrule
\end{tabular}
}
\caption{The natural control for the vowel-mark account: percentage of fully vowelled
Arabic labelled Kanuri (\texttt{knc\_Arab}) by the released script-aware models, on the
whole Qur'an (Tanzil Uthmani and Simple editions, 0.89 and 0.85 marks per letter, against
0.91 for the Bible's Hausa Ajami; the unvowelled Simple-Clean edition for contrast) and on the vowelled Qur'an and MSA lines of
our team data. Input as released, as in RQ2. Almost all of it is labelled Arabic. Tanzil
text \citep{tanzil}, CC BY 3.0, is used verbatim and not redistributed.}
\label{tab:vowelled}
\end{table}

\begin{table}[h]
\centering\small
\setlength{\tabcolsep}{2.5pt}
\resizebox{\linewidth}{!}{%
\begin{tabular}{@{}llrrrr@{}}
\toprule
Code point $\to$ label & System & With & Without & Holm $p$ & Ablation \\
\midrule
U+06D2 $\to$ Urdu & py3langid & 45.9 & 31.7 & 1.7e-4 & $-$10 \\
U+06CC $\to$ Persian & lingua & 42.2 & 26.4 & 0.032 & $-$16 \\
U+06D2 $\to$ Urdu & fastText & 2.4 & 0.8 & 0.60 & -- \\
U+067B $\to$ Sindhi & CLD3 & 7.9 & 13.2 & 1.0 & $-$1 \\
\bottomrule
\end{tabular}}
\caption{Shared code points: percentage of verses given the language a code point is
named after, with and without that code point. Holm-corrected over 11 contingency tests;
for lingua the regression coefficient's Holm $p$ is 0.054. ``Ablation'' is the change in
points when the code point is removed. The fastText effect is not robust and we make no
claim from it.}
\label{tab:shared}
\end{table}

\paragraph{Encoding variants.} Rewriting the Maghrebi f (U+06A2) and q (U+06A7) as
Mashriqi U+0641/U+0642 (737 verses altered), or as the Warsh letters U+08BB/U+08BC,
changes at most 6.5\% of any system's labels, and no variant lifts Hausa above 0.6\%.
Normalisation (alef-hamza folding, tatweel removal) changes \emph{which} wrong answer
appears: py3langid moves from majority Arabic to majority Urdu (58.7\%). This is why we
evaluate unnormalised text.

\paragraph{Orthographic consistency of the Bible.} We counted all 31,431 rows (642,266
tokens). Seven sounds are each written with a single code point, with no word spelled two
ways: f U+06A2, hooked k U+06A7, k U+0643, c U+062B, kw U+0763, hooked d U+0637 and
n U+0646.
Three further sets need human judgement, because the competing letter also writes another
sound: ts, implosive b (about 1\% of tokens) and the yeh forms (under 1\%). As argued in
\S\ref{sec:frag}, this is a property of one edited text.

\section{Classifier Experiments}
\label{app:rq3}

\paragraph{Setup.} The model is TF--IDF over character 1--5-grams within word
boundaries, with logistic regression ($C$ = 10, class-balanced). The classes are Hausa
Ajami and six FLORES contrasts, with 2,009 sentences each.
\begin{itemize}
  \item \textbf{Splits by testament.} We train on the Old Testament and FLORES dev, and
        test on the New Testament and FLORES devtest, so no verse or group crosses
        between training and test.
  \item \textbf{The cue-free transform} deletes vowel marks and format characters (U+200F
        RLM, ZWNJ), maps Hausa-only letters to their Arabic counterparts, and turns
        punctuation into spaces.
  \item \textbf{A guard on word boundaries.} The transform must leave each class's mean
        word count unchanged, within 1\,$\pm$\,0.03.
\end{itemize}
Experiments: E1 grouped 5-fold CV; E2 testament transfer; E3 learning curve (as
released); E4 truncation; E5 encoding transfer; E6--E9 cue removal (E9 = cue-free);
E10 transfer to manuscripts with a length-matched control; E11 learning curve in both
conditions with out-of-domain measures (Table~\ref{tab:cost}).

\begin{table*}[t]
\centering\small
\resizebox{\linewidth}{!}{%
\begin{tabular}{@{}lrrrr@{}}
\toprule
Test set & CANINE-C as released & CANINE-C cue-free & n-gram as released & n-gram cue-free \\
\midrule
NT + FLORES devtest: Hausa F1 & 0.9997--0.9999 & 0.9981--0.9990 & 1.0 & 0.9995 \\
NT with vowel marks stripped: Hausa recall & 0.0--0.14\% & 99.9--100\% & 0.0\% & -- \\
Manuscripts (2,458): Hausa recall & 98.9\% & 23--60\% & 98.1\% & 83.9\% \\
\quad n / k / u mapped to the Bible's code points & 98.9--99.0\% & 69--80\% & 98.3\% & 83.9\% \\
\quad NT verses cut to the same lengths & -- & -- & 99.96\% & 99.3\% \\
Fulfulde Ajami called Hausa (756 lines) & 33--36\% & 10--18\% & 29.4\% & 11.4\% \\
\bottomrule
\end{tabular}}
\caption{CANINE-C (3 seeds; ranges over seeds) vs.\ the n-gram model. CANINE-C uses
\texttt{CanineForSequenceClassification} (pooled [CLS]). GPU training is not
bit-reproducible, so we report seed ranges.}
\label{tab:canine}
\end{table*}

\section{Filter Simulation}
\label{app:filter}

\begin{figure*}[t]
\centering
\includegraphics[width=\textwidth]{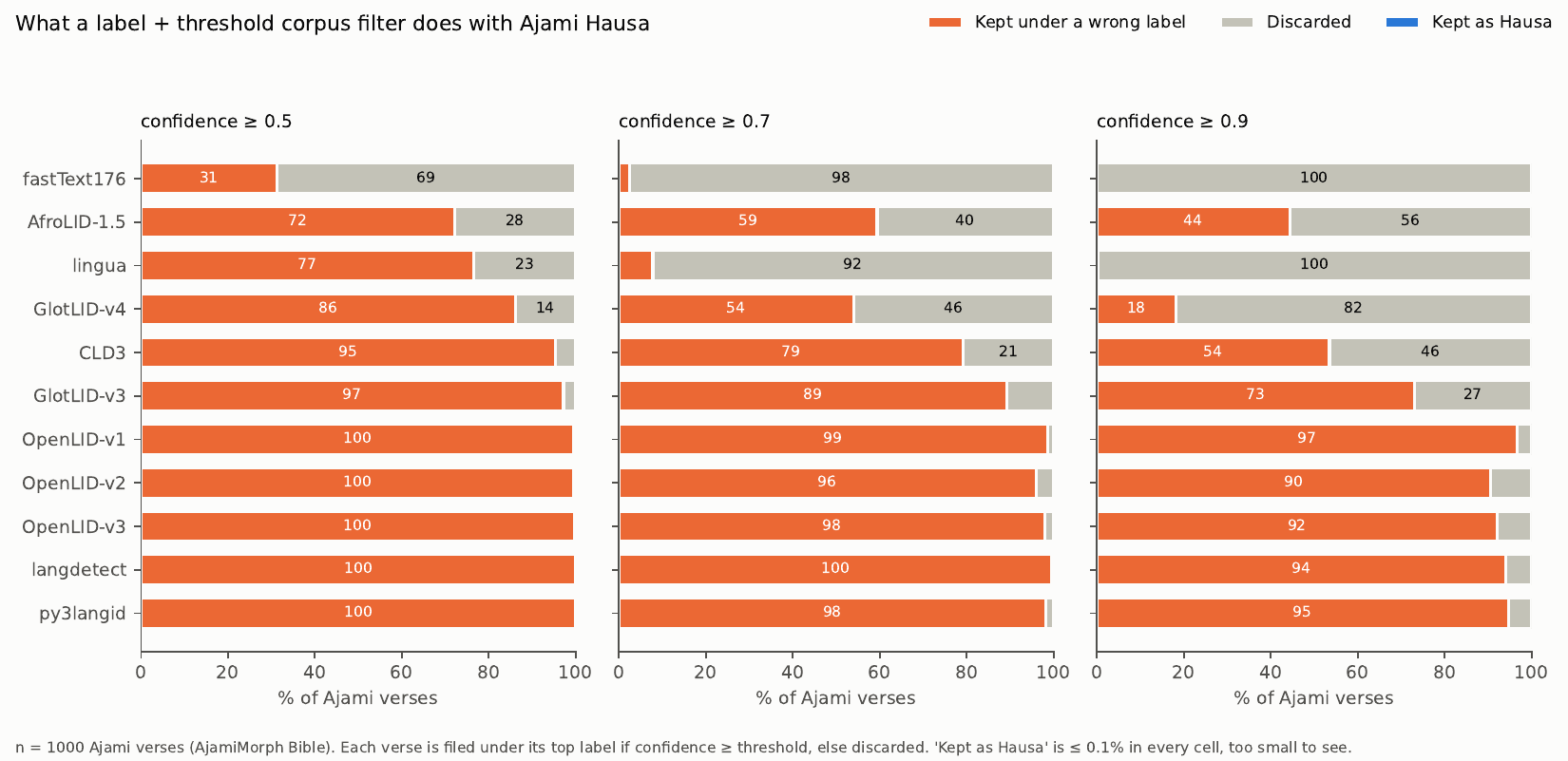}
\caption{What a label-plus-threshold filter does with the 1,000 Ajami verses at
$t$ = 0.5, 0.7 and 0.9: the share discarded, kept under a wrong label, and kept as Hausa
(at most 0.1\% for every system).}
\label{fig:filter}
\end{figure*}

\paragraph{Generic filter.} We model the LID stage of a corpus pipeline: each document is
filed under its top predicted label when that label's confidence is at least $t$, and
discarded otherwise. Every Ajami verse of the 1,000-pair sample therefore lands in one of
three buckets: discarded, kept as Hausa, or kept under a wrong label. We report
$t$ = 0.5, 0.7 and 0.9 as generic operating points (Table~\ref{tab:filterfull},
Figure~\ref{fig:filter}); a finer sweep from 0 to 0.99 is in the released results. The input
is the saved predictions of \S\ref{sec:rq2}; no model is re-run.

Nothing is ever kept as Hausa ($\leq$0.1\% in every cell). At $t = 0.9$, OpenLID v1/v2/v3
keep 96.6/90.1/92.0\% of Ajami verses under \texttt{knc\_Arab} and GlotLID v3 72.4\%;
langdetect keeps 94.0\% as Arabic, and py3langid 94.7\% (Arabic 60.3\%, Urdu 34.4\%). Only
low-confidence tools discard the text (fastText 100\%, lingua 99.8\%). Raising the
threshold moves verses from ``kept under a wrong label'' to ``discarded'', never to ``kept
as Hausa''.

\paragraph{FineWeb-2.} FineWeb-2 keeps a GlotLID-labelled document when its score reaches
the threshold configured for that label, and releases a subset only for labels with a
configuration and released data \citep{penedo-etal-2025-fineweb2}. We read the
configuration of every label GlotLID assigns to our input (124 labels) from the released
configuration files at a fixed version, and apply them to our GlotLID v3 and v4 logs
for the Bible verses and the 2,458 manuscript lines (Table~\ref{tab:fineweb}). A document
passes when its label has a configuration and its score reaches the threshold; it lands in
released data only if that label's subset was released. We simulate the LID stage only,
not FineWeb-2's later deduplication and quality filters.

We apply the configurations to both GlotLID v3 and v4, since the pipeline does not name its
version. No Ajami Hausa can be kept as Hausa, because no \texttt{hau\_Arab} label exists.
Most passes as \texttt{knc\_Arab} (threshold 0.3), for which FineWeb-2 released no subset.
Some passes into subsets that were released: Arabic-script Fulfulde, Tunisian, Chadian and
Standard Arabic, 5.8--17.9\% of verses and 34.0--47.4\% of manuscript lines.

\begin{table}[h]
\centering\small
\setlength{\tabcolsep}{3pt}
\begin{tabular}{@{}lrrr@{}}
\toprule
& \multicolumn{3}{c}{Kept under a wrong label (\%)} \\
\cmidrule(l){2-4}
System & $t$ = 0.5 & 0.7 & 0.9 \\
\midrule
OpenLID v1 & 99.6 & 98.6 & 96.7 \\
OpenLID v2 & 99.6 & 96.0 & 90.5 \\
OpenLID v3 & 99.8 & 97.9 & 92.1 \\
GlotLID v3 & 97.2 & 89.2 & 73.0 \\
GlotLID v4 & 86.1 & 54.0 & 18.2 \\
AfroLID 1.5 & 72.2 & 59.4 & 44.4 \\
CLD3 & 95.3 & 79.2 & 53.5 \\
langdetect & 100.0 & 99.6 & 94.1 \\
py3langid & 100.0 & 98.2 & 94.7 \\
lingua & 76.6 & 7.8 & 0.2 \\
fastText lid.176 & 31.3 & 2.5 & 0.0 \\
\bottomrule
\end{tabular}
\caption{Share of the 1,000 Ajami verses kept under a wrong label at threshold $t$. The
rest is discarded. Kept as Hausa: at most 0.1\% in every cell.}
\label{tab:filterfull}
\end{table}

\begin{table}[h]
\centering\small
\setlength{\tabcolsep}{3pt}
\begin{tabular}{@{}llrrr@{}}
\toprule
GlotLID & Set & Wrong label & Released & As Hausa \\
\midrule
v3 & Bible & 99.7 & 5.8 & 0 \\
v4 & Bible & 91.7 & 17.9 & 0 \\
v3 & Manuscripts & 75.9 & 47.4 & 0 \\
v4 & Manuscripts & 75.5 & 34.0 & 0 \\
\bottomrule
\end{tabular}
\caption{FineWeb-2's LID stage: percentage of inputs passing under a wrong label, of which
the share landing in a subset FineWeb-2 actually released. The configurations of all 124
labels GlotLID assigns to our input were read from the released configuration files. A label without
a configuration never becomes a subset.}
\label{tab:fineweb}
\end{table}

\section{Errors Found and Corrected}
\label{app:errors}

We list the errors we found in our own pipeline and claims, and what we did. All fixes
were made in code and re-run, never by editing outputs.
\begin{itemize}
  \item \textbf{Corpus.} 332 Bible rows held whole chapters and passed the length filter;
        we removed them, leaving 14,268 verses from 14,563.
  \item \textbf{Label parsing.} A prefix match counted Gurani (\texttt{hac\_Arab}) as
        Hausa; it now matches exact codes.
  \item \textbf{Silent failures.} Three fastText-family systems had returned an error for
        every input in an early server run, which looked like ``0\% accurate''. The
        loader now stops if more than 1\% of predictions raise.
  \item \textbf{A cue we created.} An early de-Hausa mapping introduced a punctuation
        mark (U+06D4, Arabic full stop) that itself identified Hausa; we replaced the
        mapping.
  \item \textbf{The cue-free transform.} It first turned vowel marks into spaces, so
        vowelled text split into fragments and the cue survived as spacing. A CANINE-C
        canary exposed this. We fixed the transform, withdrew the affected row, added the
        word-boundary guard, and re-ran every dependent experiment.
  \item \textbf{Manuscripts.} Logs were out of order after deduplication, and one
        manuscript was duplicated under two names (90\% shared lines); both were fixed.
  \item \textbf{Negative control.} We had used ``Arabic-like'' lines as one; the blind
        check showed them half Hausa, so we now use Fulfulde.
  \item \textbf{The learning curve.} Our first curve was measured with the vowel cue
        present; we replaced it with E11.
  \item \textbf{Plates.} 19 plates turned out to show Latin text; we excluded them from
        the headline. Screenshots offered as the Boko control were rejected in favour of
        photographs.
  \item \textbf{Withdrawn claims.} During internal review we withdrew or corrected statements
        that the data did not support:
        \begin{itemize}
          \item that a Kanuri corpus is contaminated (never measured);
          \item that CLD3 is more confident when wrong than when right (it is not:
                0.995 vs.\ 0.848);
          \item that the Bible's consistency refutes the view that Ajami is unstandardised;
          \item that U+08BB--U+08BD are in Arabic Extended-B (they are in Extended-A);
          \item that vision models' closed-prompt answers came from non-text cues (typeset,
                text-only plates show otherwise).
        \end{itemize}
\end{itemize}

\section{RQ4 Details}
\label{app:rq4}

\paragraph{Team dataset.} 2,123 rows from 800 base items: 200 Hausa sentences in up to four
forms (726 rows), their MSA translations, vocalised and unvocalised (400), 200 Qur'an verses
in four editions (Tanzil simple, KFGQPC Uthmani \d{H}af\d{s}, KFGQPC Warsh, unvocalised; 797)
and 200 constructed mixed passages. Splits are 80/10/10 by item group, with no group shared
between splits (checked). Encoding: f U+0641 and hooked k U+0642 (Kano forms U+08BB, U+08BC),
implosive b U+067E, n U+0646 (Kano U+08BD), k U+0643 (Kano U+06A9); hooked d U+0637, ts U+069F
and /e/ U+065C as in the Bible. The Bible writes f and hooked k as U+06A2 and U+06A7 and
implosive b as U+067B; the manuscripts use U+06A2, U+06A7 and U+0628. Lengths differ by class
(MSA 4.4 words, Hausa 6.2, Qur'an 12), and some letters occur only in Hausa rows.

\paragraph{OpenLID retraining.} We follow the OpenLID v2/v3 recipe as released: the
normaliser of the OpenLID v3 evaluation code, temperature sampling with $T = 0.3$ to the
original total, and fastText with softmax loss, 2 epochs, learning rate 0.8, minCount 1000,
dimension 256, character 2--5-grams, word unigrams and 1M buckets, on 24 threads. v1's
released data is already sampled, so the new class is sized by the same rule from Kanuri's
sampled count. The data revisions and every file hash are recorded. Repeat runs change the
sampling seed, the shuffle key and fastText's seed.

\paragraph{AfroLID fine-tuning.} AdamW, learning rate $2\times10^{-5}$, linear schedule with
6\% warm-up, 2 epochs, batch 32, 128 tokens, bf16; settings fixed before any result. Every
condition sees 10,000 Ajami positives (oversampled from its pool), 46,859 replay lines in 47
languages (FLORES dev) and 6,941 Arabic-script anchors (FLORES dev Arabic, Persian, Urdu,
Kurdish, Sindhi, Kanuri; team MSA and Qur'an training lines). The released model's top label
for the anchors is \texttt{hau} for 39.5\% of them, so each anchor is labelled with its best
non-Hausa label instead.

\paragraph{LLM prompting.} The open prompt of \S\ref{sec:rq2} is preceded by eight examples
drawn once from training sets (four Hausa, FLORES dev Arabic, Kanuri and Urdu, one team
Qur'an verse), logged by hash; the Bible condition swaps only the four Hausa examples. Every
condition has the same 2,793 items per model, and no answer was cut off or unparsed. Five
answers naming ``Fulah'' are scored as Fulfulde.

\paragraph{Statistics.} Items cluster: team lines by sentence group (20 in the test set),
manuscript lines by manuscript group (23), Fulfulde lines by document (5), Bible verses by
book (27). Each reported interval is the wider of the Wilson interval and a percentile
cluster bootstrap ($B$ = 2,000). Paired comparisons use exact McNemar tests with Holm
correction within each family, and we call a difference robust only if it also has a cluster
bootstrap interval excluding 0 and at least 10 clusters; no Fulfulde comparison qualifies.
Every contrast is in \texttt{data/rq4/analysis/results.json}.

\paragraph{Hausa next to Arabic (Experiment B).} Each Hausa test sentence (73 team, 200
Bible, seed 42) appears alone, with an Arabic formula before or after it, and with a Qur'an
verse before or after it. The verse comes from the team Qur'an test split, on which no system
was trained or anchored, and each sentence's before/after forms share the same verse or
formula, so all comparisons are paired. The formulas are the Arabic segments of the
dataset's ``Hausa + Arabic formula'' passages. OpenLID ignores word order (word unigrams), so
its before and after forms are identical. AfroLID reads at most 128 tokens, and a verse
placed first hides more than half of the Hausa in 38 of 200 Bible items; on the sentences
whose five forms all fit, AfroLID trained on both sources is at 87.6\% verse-first against
94.4\% verse-last, so most
of the larger gap on all items (70.5 vs.\ 97.0\%) is truncation. For word tagging, each word
of the 200 mixed passages is labelled by classifying the three-word window centred on it (a
choice fixed before any result); gold labels come from the dataset's segment spans. 88 of
the passages' 110 Qur'an segments are training-split verses that AfroLID saw as anchors,
which favours AfroLID on the Arabic side. The LLMs use the team 8-shot prompt (rebuilt and
checked against its logged hashes); an answer naming both Hausa and Arabic counts as Hausa.

\begin{table*}[t]
\centering\small

\begin{tabular}{@{}lrrrrrrr@{}}
\toprule
& \multicolumn{4}{c}{Team sentence labelled Hausa (\%)} & \multicolumn{3}{c}{Mixed passages, word tagging} \\
\cmidrule(lr){2-5}\cmidrule(l){6-8}
System & alone & +formula & +verse & verse+ & word acc. & Hausa F1 & boundary F1 \\
\midrule
OpenLID v3, team & 90.4 & 76.7 & 39.7 & 39.7 & 92.1 & 89.5 & 69.8 \\
OpenLID v3, Bible & 52.1 & 46.6 & 15.1 & 15.1 & 79.9 & 68.6 & 43.1 \\
OpenLID v3, both & 89.0 & 78.1 & 42.5 & 42.5 & 91.4 & 88.7 & 70.9 \\
AfroLID, team & 97.3 & 82.2 & 35.6 & 13.7 & 84.9 & 81.9 & 48.1 \\
AfroLID, Bible & 47.9 & 32.9 & 20.5 & 11.0 & 66.0 & 40.4 & 24.1 \\
AfroLID, both & 91.8 & 74.0 & 38.4 & 26.0 & 79.0 & 76.6 & 34.8 \\
Qwen 3.6, 8-shot team & 84.9 & 63.0 & 39.7 & 46.6 & -- & -- & -- \\
Gemma 4, 8-shot team & 80.8 & 83.6 & 67.1 & 37.0 & -- & -- & -- \\
All words Arabic & -- & -- & -- & -- & 60.4 & 0.0 & 0.0 \\
All words Hausa & -- & -- & -- & -- & 39.6 & 56.7 & 0.0 \\
\bottomrule
\end{tabular}

\caption{Experiment B (constructed data). Left: percentage of the 73 team test sentences
labelled Hausa alone, with an Arabic formula after it, a Qur'an verse after it, and the
verse before it. Right: word tagging of the 200 mixed passages (3,309 words, 225 gold
boundaries; a boundary counts if within one word).}
\label{tab:codemix}
\end{table*}

\begin{table*}[t]
\centering\small

\begin{tabular}{@{}lllll@{}}
\toprule
Run & Team test & Bible NT & Manuscripts & Fulfulde (false pos.) \\
\midrule
\texttt{openlid-v3-team} & 90.4 [81.5, 95.9] & 86.7 [84.5, 88.7] & 93.3 [90.8, 95.1] & 0.8 [0.1, 6.8] \\
\texttt{openlid-v3-bible\_chars} & 35.6 [21.1, 50.0] & 99.8 [99.3, 100.0] & 36.0 [29.2, 42.5] & 0.3 [0.0, 1.3] \\
\texttt{openlid-v3-bible\_lines} & 37.0 [22.7, 51.4] & 99.9 [99.4, 100.0] & 39.8 [32.5, 46.6] & 0.4 [0.1, 1.3] \\
\texttt{openlid-v3-bible} & 52.1 [37.5, 64.5] & 100 [99.6, 100.0] & 60.1 [52.8, 66.0] & 0.4 [0.1, 1.3] \\
\texttt{openlid-v3-both} & 89.0 [79.8, 94.7] & 100 [99.6, 100.0] & 96.0 [93.7, 97.5] & 1.6 [0.7, 8.7] \\
\texttt{openlid-v2-both} & 86.3 [76.6, 92.4] & 100 [99.6, 100.0] & 97.6 [95.7, 98.7] & 4.8 [1.5, 22.1] \\
\texttt{openlid-v1-both} & 91.8 [83.2, 97.4] & 100 [99.6, 100.0] & 97.9 [96.0, 98.9] & 6.9 [1.9, 29.3] \\
\texttt{afrolid-released} & 31.5 [21.6, 42.9] & 0.8 [0.2, 1.6] & 3.7 [2.6, 5.0] & 10.7 [1.6, 15.3] \\
\texttt{afrolid-team-s0} & 97.3 [90.5, 100.0] & 6.1 [4.0, 8.0] & 13.6 [10.7, 16.5] & 0.4 [0.0, 1.3] \\
\texttt{afrolid-bible\_chars-s0} & 28.8 [15.9, 42.9] & 96.8 [95.5, 97.7] & 53.0 [48.7, 57.8] & 2.5 [0.5, 9.4] \\
\texttt{afrolid-bible\_lines-s0} & 31.5 [16.7, 45.5] & 99.3 [98.6, 99.7] & 66.3 [62.0, 71.7] & 5.6 [1.0, 16.2] \\
\texttt{afrolid-bible-s0} & 47.9 [35.2, 59.2] & 99.8 [99.3, 100.0] & 73.3 [68.4, 77.9] & 7.1 [1.5, 20.9] \\
\texttt{afrolid-both-s0} & 91.8 [83.2, 97.2] & 99.8 [99.3, 100.0] & 82.4 [77.0, 86.6] & 7.4 [2.6, 22.1] \\
\texttt{llm-qwen3.6-35b-a3b-team} & 84.9 [75.0, 93.2] & 98.4 [96.6, 99.6] & 98.0 [96.9, 98.8] & 24.7 [8.5, 75.0] \\
\texttt{llm-qwen3.6-35b-a3b-bible} & 71.2 [57.1, 82.9] & 99.8 [98.9, 100.0] & 91.2 [89.3, 92.8] & 27.7 [20.5, 72.2] \\
\texttt{llm-gemma-4-31b-team} & 80.8 [70.3, 89.0] & 91.0 [87.8, 94.2] & 81.0 [76.5, 84.1] & 16.3 [3.6, 39.4] \\
\texttt{llm-gemma-4-31b-bible} & 65.8 [52.1, 77.6] & 99.8 [98.9, 100.0] & 94.0 [91.0, 96.1] & 47.0 [37.5, 70.8] \\
\bottomrule
\end{tabular}

\caption{Single runs (OpenLID seed 42, AfroLID seed 0) with 95\% intervals (the wider of
Wilson and cluster bootstrap). LLM rows are on subsamples (Table~\ref{tab:rq4}).}
\label{tab:rq4ci}
\end{table*}

\paragraph{Encoding-controlled runs.} Table~\ref{tab:enc} reports OpenLID v3 retrained on a
second machine (same recipe, data revision and seed 42) with the Hausa pools of
\S\ref{sec:rq4}. ``n, k written'' gives the convention of the pool: Bible (U+0646, U+0643),
manuscripts (U+08BD, U+06A9; the Bible-to-manuscript rewrite also maps U+064F to U+08F8), or
both. Test-time variants of the 2,458 manuscript lines: n, k and u mapped to the Bible's code
points (the inverse rewrite), and the two Hausa-only marks replaced by plain Arabic letters
(U+065C$\to$U+0650, U+069F$\to$U+0637). ``Unmarked'' is the 2,047 unique Hausa lines with
neither mark. Rerunning the paper's team, Bible (141 and 9,958 verses), combined and control
conditions on this machine gives 88.6--100\% label agreement with the paper's runs on every
test set except the 21 constructed mixed lines (85.7\%). The AfroLID rows fine-tune AfroLID
1.5 on the same machine (seed 0, recipe of \S\ref{sec:rq4}); its team and Bible runs were
retrained there as baselines, since their manuscript rates moved from 13.6 to 15.1\% and
from 73.3 to 78.7\%, and AfroLID conditions are compared only with each other.

\begin{table*}[t]
\centering\scriptsize
\setlength{\tabcolsep}{3pt}
\resizebox{\textwidth}{!}{
\begin{tabular}{@{}lrlrrrrrrrr@{}}
\toprule
& & n, k & & & \multicolumn{4}{c}{Manuscripts} & \multicolumn{2}{c}{False positives} \\
\cmidrule(lr){6-9}\cmidrule(l){10-11}
Hausa training data & Lines & written & Team & Bible NT & as is & n/k/u$\to$Bible & marks$\to$plain & unmarked & Fulfulde & Kanuri \\
\midrule
\multicolumn{11}{@{}l}{\textit{OpenLID v3, seed 42}} \\
none (control) & 0 & -- & 0.0 {\tiny[0.0, 5.0]} & 0.0 {\tiny[0.0, 0.4]} & 0.0 {\tiny[0.0, 0.2]} & 0.0 {\tiny[0.0, 0.2]} & 0.0 {\tiny[0.0, 0.2]} & 0.0 {\tiny[0.0, 0.2]} & 0.0 {\tiny[0.0, 0.5]} & 0.0 {\tiny[0.0, 0.4]} \\
team, all forms & 583 & both & 90.4 {\tiny[81.5, 95.9]} & 87.3 {\tiny[85.1, 89.2]} & 94.5 {\tiny[92.3, 96.0]} & 90.4 {\tiny[87.3, 92.5]} & 93.2 {\tiny[90.9, 94.8]} & 78.8 {\tiny[71.9, 83.4]} & 2.2 {\tiny[0.4, 15.6]} & 0.2 {\tiny[0.0, 0.7]} \\
team without Kano rows & 424 & Bible & 86.3 {\tiny[76.6, 93.5]} & 81.8 {\tiny[79.3, 84.4]} & 70.8 {\tiny[64.2, 76.6]} & 88.2 {\tiny[84.4, 91.0]} & 63.4 {\tiny[58.4, 68.6]} & 50.4 {\tiny[44.2, 55.1]} & 0.3 {\tiny[0.0, 2.3]} & 0.2 {\tiny[0.0, 0.7]} \\
team, Kano rows only & 159 & MS & 28.8 {\tiny[19.7, 40.0]} & 0.6 {\tiny[0.2, 1.3]} & 77.3 {\tiny[74.5, 80.2]} & 3.6 {\tiny[2.2, 4.8]} & 72.5 {\tiny[69.4, 75.6]} & 63.6 {\tiny[58.4, 67.1]} & 2.0 {\tiny[0.5, 10.9]} & 0.0 {\tiny[0.0, 0.4]} \\
team, fully vowelled rows only & 160 & Bible & 69.9 {\tiny[58.6, 79.2]} & 73.2 {\tiny[70.1, 76.4]} & 73.2 {\tiny[65.2, 79.3]} & 86.0 {\tiny[81.6, 89.3]} & 65.8 {\tiny[59.0, 71.8]} & 45.9 {\tiny[40.6, 49.9]} & 0.8 {\tiny[0.1, 4.7]} & 0.0 {\tiny[0.0, 0.4]} \\
Bible, 141 verses & 141 & Bible & 30.1 {\tiny[15.3, 44.9]} & 99.7 {\tiny[99.1, 100.0]} & 35.6 {\tiny[28.7, 41.9]} & 72.4 {\tiny[66.6, 77.3]} & 24.9 {\tiny[19.9, 29.8]} & 19.9 {\tiny[16.2, 23.1]} & 0.3 {\tiny[0.0, 1.3]} & 0.0 {\tiny[0.0, 0.4]} \\
Bible, 9,958 verses & 9,958 & Bible & 49.3 {\tiny[34.7, 62.2]} & 100 {\tiny[99.6, 100.0]} & 54.8 {\tiny[46.6, 61.6]} & 84.5 {\tiny[80.5, 87.7]} & 45.5 {\tiny[39.7, 50.2]} & 38.8 {\tiny[32.7, 43.5]} & 0.4 {\tiny[0.1, 1.3]} & 0.0 {\tiny[0.0, 0.4]} \\
Bible, n/k/u as in manuscripts & 9,958 & MS & 26.0 {\tiny[17.3, 37.1]} & 34.9 {\tiny[30.1, 38.7]} & 97.2 {\tiny[95.2, 98.2]} & 9.9 {\tiny[5.9, 13.7]} & 96.3 {\tiny[94.3, 97.5]} & 82.7 {\tiny[75.6, 87.4]} & 7.7 {\tiny[1.5, 29.9]} & 0.0 {\tiny[0.0, 0.4]} \\
team + Bible & 10,541 & both & 87.7 {\tiny[78.2, 93.4]} & 100 {\tiny[99.6, 100.0]} & 96.0 {\tiny[93.6, 97.5]} & 97.1 {\tiny[94.9, 98.4]} & 93.9 {\tiny[91.5, 95.5]} & 78.5 {\tiny[71.4, 83.3]} & 1.3 {\tiny[0.5, 6.7]} & 0.1 {\tiny[0.0, 0.6]} \\
\midrule
\multicolumn{11}{@{}l}{\textit{AfroLID 1.5 fine-tuned, seed 0}} \\
team, all forms & 583 & both & 97.3 {\tiny[90.5, 100.0]} & 6.1 {\tiny[3.5, 8.2]} & 15.1 {\tiny[12.1, 18.2]} & 20.0 {\tiny[14.9, 24.1]} & 24.6 {\tiny[19.8, 28.5]} & 30.9 {\tiny[24.7, 35.6]} & 0.7 {\tiny[0.0, 1.5]} & 1.7 {\tiny[1.0, 2.7]} \\
team without Kano rows & 424 & Bible & 97.3 {\tiny[90.5, 100.0]} & 2.4 {\tiny[1.3, 3.5]} & 5.3 {\tiny[3.5, 6.9]} & 19.2 {\tiny[14.1, 23.6]} & 6.8 {\tiny[4.7, 8.6]} & 12.4 {\tiny[10.0, 14.2]} & 1.1 {\tiny[0.4, 2.1]} & 2.2 {\tiny[1.4, 3.3]} \\
team, Kano rows only & 159 & MS & 50.7 {\tiny[39.5, 61.8]} & 0.2 {\tiny[0.0, 0.7]} & 14.0 {\tiny[11.8, 16.4]} & 1.6 {\tiny[1.1, 2.2]} & 27.5 {\tiny[23.0, 31.1]} & 31.2 {\tiny[26.1, 35.1]} & 0.7 {\tiny[0.0, 1.9]} & 0.0 {\tiny[0.0, 0.4]} \\
Bible, 9,958 verses & 9,958 & Bible & 47.9 {\tiny[34.7, 59.7]} & 99.8 {\tiny[99.3, 100.0]} & 78.7 {\tiny[74.9, 82.8]} & 72.1 {\tiny[65.2, 77.9]} & 82.1 {\tiny[78.0, 85.6]} & 71.7 {\tiny[63.3, 77.5]} & 11.9 {\tiny[3.4, 33.6]} & 1.4 {\tiny[0.7, 2.3]} \\
Bible, n/k/u as in manuscripts & 9,958 & MS & 24.7 {\tiny[15.8, 35.6]} & 63.5 {\tiny[59.3, 67.1]} & 94.0 {\tiny[91.9, 95.4]} & 27.1 {\tiny[18.6, 34.9]} & 93.8 {\tiny[91.7, 95.3]} & 79.4 {\tiny[71.7, 84.5]} & 21.2 {\tiny[3.7, 63.9]} & 0.0 {\tiny[0.0, 0.4]} \\
\bottomrule
\end{tabular}
}
\caption{OpenLID v3 and fine-tuned AfroLID with encoding-controlled Hausa pools (second
machine): percentage labelled Hausa (\texttt{hau\_Arab}, or AfroLID's \texttt{hau}), with 95\%
intervals (the wider of Wilson and cluster bootstrap). Team $n$ = 73, Bible NT 1,000,
manuscripts 2,458 (unmarked 2,047), Fulfulde 756, FLORES Kanuri 1,012. No OpenLID run labels
more than 0.4\% of any Tanzil Qur'an edition Hausa; AfroLID runs label up to 15.9\%.}
\label{tab:enc}
\end{table*}

\paragraph{GlotLID v4, second release.} Released on 15 December 2026, it replaced the first
v4 release under the same file name; the first remains under the repository tag
\texttt{v4-first}, which is what our main runs used. We ran both on the same inputs, as
released (Table~\ref{tab:glot2}).

\begin{table}[t]
\centering\scriptsize
\setlength{\tabcolsep}{3pt}
\resizebox{\linewidth}{!}{
\begin{tabular}{@{}lrrr@{}}
\toprule
& v4, first & \multicolumn{2}{c}{v4, second release} \\
\cmidrule(lr){2-2}\cmidrule(l){3-4}
Hausa Ajami set & \texttt{knc} & \texttt{hau\_Arab} [95\% CI] & \texttt{knc} \\
\midrule
Bible, RQ2 sample (1,000 verses) & 73.9 & 100 [99.6, 100.0] & 0.0 \\
Bible NT test (1,000) & 78.3 & 100 [99.6, 100.0] & 0.0 \\
Team test (73) & 68.5 & 43.8 [27.5, 58.7] & 20.5 \\
Manuscripts (2,458) & 46.3 & 51.5 [46.1, 55.4] & 8.5 \\
\quad n, k, u mapped to Bible codepoints & 77.1 & 89.0 [86.1, 91.1] & 5.0 \\
\quad U+065C, U+069F replaced by plain letters & 62.2 & 43.6 [40.0, 46.6] & 22.2 \\
Manuscript lines without either mark (2,047) & 42.8 & 38.7 [33.1, 43.1] & 9.5 \\
\midrule
Other language & & \texttt{hau\_Arab} [95\% CI] & \\
\midrule
Fulfulde Ajami manuscripts & & 0.3 [0.0, 1.0] & \\
FLORES Kanuri (Arabic) & & 0.0 [0.0, 0.4] & \\
FLORES Arabic & & 0.0 [0.0, 0.4] & \\
FLORES Persian & & 0.0 [0.0, 0.4] & \\
FLORES Urdu & & 0.0 [0.0, 0.4] & \\
FLORES Central Kurdish & & 0.0 [0.0, 0.4] & \\
FLORES Sindhi & & 0.0 [0.0, 0.4] & \\
Team MSA & & 0.0 [0.0, 8.8] & \\
Team Qur'an & & 0.0 [0.0, 4.6] & \\
Tanzil Qur'an, Uthmani & & 0.1 [0.0, 0.2] & \\
Tanzil Qur'an, Simple & & 0.0 [0.0, 0.1] & \\
Tanzil Qur'an, unvowelled & & 0.0 [0.0, 0.1] & \\
\bottomrule
\end{tabular}
}
\caption{The two GlotLID v4 releases on the same inputs: percentage labelled Kanuri
(\texttt{knc\_Arab}) and, for the second release, Hausa (\texttt{hau\_Arab}), with 95\%
intervals (the wider of Wilson and cluster bootstrap). The second release's label source is
not documented.}
\label{tab:glot2}
\end{table}

\paragraph{The paper's models on the review sets.} We evaluated the saved models of
Table~\ref{tab:rq4} on the review test sets without retraining (Table~\ref{tab:revsets}).
Each model first predicted the 2,458 manuscript lines again and matched its original log on
every line (26 models).

\begin{table*}[t]
\centering\scriptsize
\setlength{\tabcolsep}{3pt}
\resizebox{\textwidth}{!}{
\begin{tabular}{@{}llrrrrrrr@{}}
\toprule
& & \multicolumn{4}{c}{Manuscripts} & \multicolumn{3}{c}{Tanzil Qur'an (false positives)} \\
\cmidrule(lr){3-6}\cmidrule(l){7-9}
System & Hausa training data & as is & n/k/u$\to$Bible & marks$\to$plain & unmarked & Uthmani & Simple & unvowelled \\
\midrule
OpenLID v3 & team & 93.3 {\tiny[90.8, 95.1]} & 89.1 {\tiny[85.0, 92.0]} & 91.7 {\tiny[89.1, 93.5]} & 75.8 {\tiny[69.0, 80.3]} & 0.0 {\tiny[0.0, 0.1]} & 0.2 {\tiny[0.1, 0.3]} & 0.0 {\tiny[0.0, 0.1]} \\
 & Bible, 9,958 verses & 60.1 {\tiny[52.8, 66.0]} & 87.4 {\tiny[84.0, 90.1]} & 49.8 {\tiny[44.8, 53.8]} & 44.3 {\tiny[38.1, 49.4]} & 0.0 {\tiny[0.0, 0.1]} & 0.0 {\tiny[0.0, 0.1]} & 0.0 {\tiny[0.0, 0.1]} \\
 & both & 96.0 {\tiny[93.7, 97.5]} & 97.2 {\tiny[95.0, 98.4]} & 94.4 {\tiny[92.0, 96.0]} & 80.7 {\tiny[73.5, 85.6]} & 0.1 {\tiny[0.0, 0.2]} & 0.2 {\tiny[0.1, 0.4]} & 0.0 {\tiny[0.0, 0.1]} \\
OpenLID v2 & both & 97.6 {\tiny[95.7, 98.7]} & 96.4 {\tiny[93.9, 98.1]} & 96.3 {\tiny[94.3, 97.7]} & 82.9 {\tiny[75.5, 87.5]} & 0.1 {\tiny[0.0, 0.2]} & 0.3 {\tiny[0.2, 0.4]} & 0.0 {\tiny[0.0, 0.1]} \\
OpenLID v1 & both & 97.9 {\tiny[96.0, 98.9]} & 97.2 {\tiny[95.2, 98.4]} & 97.4 {\tiny[95.6, 98.5]} & 83.9 {\tiny[76.6, 88.4]} & 0.4 {\tiny[0.2, 0.5]} & 0.6 {\tiny[0.5, 0.9]} & 0.0 {\tiny[0.0, 0.1]} \\
\midrule
AfroLID 1.5 & none (released) & 3.7 {\tiny[2.6, 5.0]} & 3.7 {\tiny[2.5, 4.9]} & 6.1 {\tiny[3.9, 8.2]} & 8.7 {\tiny[7.0, 10.1]} & 1.7 {\tiny[1.5, 2.1]} & 1.7 {\tiny[1.4, 2.0]} & 14.4 {\tiny[13.5, 15.3]} \\
 & team & 13.6 {\tiny[10.7, 16.5]} & 20.7 {\tiny[15.7, 24.9]} & 22.1 {\tiny[17.3, 25.8]} & 27.6 {\tiny[21.8, 31.7]} & 0.6 {\tiny[0.4, 0.8]} & 1.0 {\tiny[0.7, 1.2]} & 0.9 {\tiny[0.7, 1.2]} \\
 & Bible, 9,958 verses & 73.3 {\tiny[68.4, 77.9]} & 68.9 {\tiny[61.2, 75.5]} & 79.5 {\tiny[74.9, 83.4]} & 68.7 {\tiny[59.9, 74.7]} & 13.8 {\tiny[12.9, 14.7]} & 3.9 {\tiny[3.5, 4.4]} & 0.0 {\tiny[0.0, 0.1]} \\
 & both & 82.4 {\tiny[77.0, 86.6]} & 81.9 {\tiny[75.6, 86.9]} & 86.8 {\tiny[82.0, 90.6]} & 77.8 {\tiny[69.4, 83.6]} & 11.3 {\tiny[10.5, 12.1]} & 5.6 {\tiny[5.1, 6.2]} & 1.5 {\tiny[1.2, 1.8]} \\
\bottomrule
\end{tabular}
}
\caption{The models of Table~\ref{tab:rq4} (OpenLID seed 42, AfroLID seed 0) on the review
test sets: percentage labelled Hausa (\texttt{hau\_Arab}, or AfroLID's \texttt{hau}), with
95\% intervals (the wider of Wilson and cluster bootstrap). Manuscript variants as in
Table~\ref{tab:enc}; Tanzil Qur'an, 6,236 verses per edition.}
\label{tab:revsets}
\end{table*}

\paragraph{Other languages.} On the second machine (seed 42), we retrained OpenLID v3 on its
full training data with and without the Hausa Ajami class (team and Bible data) and ran both
models on all 206,432 FLORES-200 devtest sentences (Table~\ref{tab:flores}). Accuracy is
computed over the 181 non-Hausa languages whose label the model has; McNemar tests per
language are Holm-corrected. 0.56\% of sentences change label; no language changes significantly.

\begin{table}[t]
\centering\scriptsize
\setlength{\tabcolsep}{3pt}
\resizebox{\columnwidth}{!}{
\begin{tabular}{@{}lrrrrr@{}}
\toprule
FLORES-200 devtest & Sentences & \texttt{hau\_Arab} & Acc.\ control & Acc.\ with class & Holm $p$ \\
\midrule
All 203 non-Hausa languages & 205,420 & 1 & 97.2 & 97.2 & -- \\
\midrule
\texttt{knc\_Arab} (false positive) & 1,012 & 1 & 54.2 & 54.1 & 1.00 \\
\texttt{cjk\_Latn} (largest drop) & 1,012 & 0 & 83.7 & 82.1 & 1.00 \\
\texttt{hrv\_Latn} (largest gain) & 1,012 & 0 & 78.2 & 80.2 & 0.93 \\
\bottomrule
\end{tabular}
}
\caption{OpenLID v3 retrained without (control) and with the Hausa Ajami class on the
FLORES-200 devtest: sentences labelled \texttt{hau\_Arab} and accuracy (\%). The overall
accuracy pools the 181 languages the model has a label for.}
\label{tab:flores}
\end{table}

\section{Consistency Check}
\label{app:audit}

A separate script re-implements label parsing and reads the raw files and logs directly,
without importing the pipeline's helpers, and checks 70 claims; all pass. It was written by
the same team, so it shares our reading of what the logs mean: it is a consistency check,
not an independent audit. Among the checks:
\begin{itemize}
  \item \textbf{Provenance:} every source file matches its recorded hash.
  \item \textbf{Corpus:} the cleaned corpus counts and the sample membership.
  \item \textbf{Labels:} every label inventory is read from the model files.
  \item \textbf{Prediction logs:} every log covers exactly its source items, in order,
        with no errors.
  \item \textbf{Recomputation:} every reported rate is recomputed from the logs (Bible,
        manuscripts, LLMs, vision models, the filter simulation including FineWeb-2,
        CANINE-C, E10 and E11).
  \item \textbf{Answer parsing:} a second, separately written parser agrees with the main
        one on whether every LLM and vision-model answer says Hausa.
  \item \textbf{No corpus text in the logs:} the answers contain no Arabic-script text.
  \item \textbf{Mechanism:} the training-data vowel measurements are reproduced by
        separate code.
  \item \textbf{Human checks:} the blind-check samples are drawn from the data as stated.
  \item \textbf{External figures:} the GlotScript figures are recomputed from the pinned
        resource file.
  \item \textbf{RQ4:} every run summary, and every number in Tables~\ref{tab:rq4}
        and~\ref{tab:codemix}, is recomputed from the prediction logs; the size-matched
        pools, repeat runs, item coverage and absence of corpus text are checked.
\end{itemize}

\end{document}